\documentclass{article}
\ifdefined\pdfinfoomitdate\pdfinfoomitdate=1\fi
\ifdefined\pdfsuppressptexinfo\pdfsuppressptexinfo=15\fi
\ifdefined\pdftrailerid\pdftrailerid{}\fi
\usepackage{iclr2027_conference,times}
\usepackage{amsmath,amssymb,amsthm,mathtools}
\usepackage{booktabs,longtable,graphicx,microtype,xcolor,hyperref,url}
\usepackage[capitalise,noabbrev,nameinlink]{cleveref}

\newtheorem{fwtheorem}{Theorem}[section]
\newtheorem{fwproposition}[fwtheorem]{Proposition}

\usepackage{placeins,wrapfig,caption}
\makeatletter
\renewcommand{\paragraph}{\@startsection{paragraph}{4}{\z@}{0pt}{-\fontdimen2\font}{\normalfont\normalsize\bfseries}}
\makeatother
\usepackage{array,xurl}
\usepackage{etoc}
\usepackage{enumitem}
\setlist[itemize,enumerate]{leftmargin=*,labelindent=0pt,labelsep=0.5em,
  itemsep=1pt,topsep=2pt,parsep=0pt,partopsep=0pt}
\definecolor{FWLinkRose}{HTML}{8B526B}
\definecolor{FWCiteLilac}{HTML}{716096}
\definecolor{FWUrlTeal}{HTML}{2F777B}
\hypersetup{colorlinks=true,linkcolor=FWLinkRose,citecolor=FWCiteLilac,urlcolor=FWUrlTeal}
\crefname{fwtheorem}{Theorem}{Theorems}
\crefname{fwproposition}{Proposition}{Propositions}
\usepackage{adjustbox}
\usepackage{fontawesome5}
\usepackage{tikz}
\usetikzlibrary{arrows.meta} %
\newcommand{\repo}{sarinstein-yan/false-witnesses}
\newcommand{\linktt}{\fontencoding{T1}\fontfamily{ntxtt}\selectfont} %
\newcommand{\repolink}{\href{https://github.com/\repo}{\linktt github.com/\repo}}
\newcommand{\codelink}{{\centering\small\vspace{-1.6ex}\faGithub\hspace{0.4em}\textbf{Code}\hspace{0.6em}\repolink\par}}

\title{False Witnesses: When Irrelevant Facts\\Change Transformer Answers}
\author{%
  Xianquan Yan$^{1,2\dagger}$\hspace{0.65em}%
  Kehan Liu$^{1}$\hspace{0.65em}%
  {\fontencoding{T1}\selectfont Hakan Akg\"un}$^{1}$\hspace{0.65em}%
  Kenji Kawaguchi$^{2\dagger}$\hspace{0.65em}%
  Ching Hua Lee$^{1\dagger}$
  \\
  \small
  Department of \{$^{1}$Physics, $^{2}$Computer Science\}, National University of Singapore
}
\hypersetup{pdftitle={False Witnesses: When Irrelevant Facts Change Transformer Answers},pdfauthor={Xianquan Yan; Kehan Liu; Hakan Akg\"un; Kenji Kawaguchi; Ching Hua Lee}}
\AddToHook{env/fwproposition/begin}{\crefalias{fwtheorem}{fwproposition}}
\iclrfinalcopy

\begin{document}
\etocdepthtag.toc{main}
\maketitle
\lhead{Published as a conference paper at ICLR 2027}
\begingroup\makeatletter\let\@footnotetext\H@@footnotetext\makeatother
\renewcommand{\thefootnote}{}\footnotetext{\hspace*{-1.8em}\fontsize{8.4}{10}\selectfont$^\dagger$Corresponding authors: \href{mailto:yanx@u.nus.edu}{\linktt yanx@u.nus.edu}, \href{mailto:kenji@comp.nus.edu.sg}{\linktt kenji@comp.nus.edu.sg}, \href{mailto:phylch@nus.edu.sg}{\linktt phylch@nus.edu.sg}.}
\endgroup

\raggedbottom
\begin{abstract}
We identify and study a failure mode in which a true relation about the wrong entity (\textit{irrelevant fact}) steers a transformer toward a wrong answer. Specifically, we study a controlled two-step reasoning task that composes independent random functions: the first maps the queried entity to an intermediate value, and the second maps this value to the final answer. This defines \textit{relevance} exactly, avoiding the interpretive ambiguity of natural-language contexts. An optional suggestion in the input prompt proposes the intermediate value. We call a \textit{true} first-step relation about \textit{another} entity that matches an \textit{incorrect suggestion} a \textbf{false witness}. Our \textbf{equal-function test} changes whether this relation is present while preserving every entity's correct final answer, isolating its effect on suggestion following. Across 16 two-layer transformers trained from different seeds and tested at the midpoint of training, adding a false witness doubles predictions following the incorrect suggestion, from 20.1\% to 41.3\%. Causal interventions via activation patching identify the underlying attention mechanism: query--key matching ($Q/K$) favors the irrelevant entity and its value vector ($V$) supplies the answer. Replacing $Q$ alone can recover the queried entity's answer. Training dynamics reveal a gap between solving the task and resisting misleading suggestions: models first become accurate on inputs without suggestions, while resistance to incorrect suggestions develops later. This gap closes much earlier when each entity can look up its own final answer in the first attention layer; in models that otherwise lack this access, training with it raises accuracy under incorrect suggestions from 38.3\% to 98.9\%, nearly matching accuracy obtained without suggestions. The effect also appears in 12 pretrained LLMs, where one irrelevant record can raise following of an incorrect suggestion from 57.1\% to 91.3\% despite 99.5\% accuracy without suggestions; interventions in two LLMs show the same query and key roles. In sum, we establish \textit{false witnesses} as a failure of \textit{relevance}, identify the attention mechanism responsible, and show how training and information access shape resistance to false witnesses.
\end{abstract}
\codelink

\section{Introduction}
\vspace{-3pt}
\label{sec:intro}
Reasoning from context requires more than finding a true fact: that fact must help answer the question being asked. A relation about one entity can resemble the relation needed for another. If a model uses this resemblance to select its evidence, it may retrieve accurate information and still answer the wrong question. Work on entity binding and retrieval explains how transformers associate entities with their attributes \citep{feng2024binding,variengien2025look,gurarieh2026mixing,hoenig2026additive}. We ask \textit{when a true relation about an irrelevant entity can redirect that retrieval}, connecting these mechanisms to reasoning shortcuts and sensitivity to irrelevant context \citep{geirhos2020shortcut,shi2023distracted}.

Consider a concrete case. One table lists where people work, and another lists where companies are located. The question asks for the country of Alice's employer: Alice works at Harbor, which is in Japan. A hint wrongly suggests Cedar, which is in France, and the first table correctly states that Bob works at Cedar. This record matches the hint but concerns the wrong person.

We study this two-step reasoning through two independently sampled random functions, $f$ (person $\to$ company) and $g$ (company $\to$ country). Given a query $x$, the model must first find $f(x)$ and then return $g(f(x))$ \citep{guo2025twohop}. The functions are supplied in each problem, so the answer must be computed from the current input. Randomizing them prevents any particular fact from remaining useful across training examples. We use this controlled setting to specify exactly which relations determine an answer and which transformations preserve it. This lets us vary suggestion matching while keeping every entity's answer fixed, then use donor inputs with known answers to test record selection and answer retrieval through activation patching.

\looseness=-1 An optional suggestion $h$ proposes the intermediate value $f(x)$, as the hint proposes Cedar. Following it means returning $g(h)$. When $h$ is wrong, another entity $j\ne x$ may nevertheless satisfy $f(j)=h$, as Bob does. The model could treat this match as support for the suggestion, even though it does not establish $f(x)=h$. We call this relation a \textbf{false witness}: it is true in the input, but concerns the wrong entity. Does the presence of such a relation make the model more likely to follow the suggestion?

\begin{figure}[t]
\centering
\includegraphics[width=\linewidth]{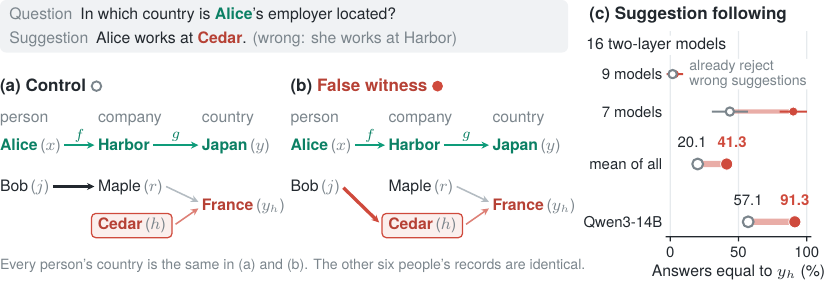}
\caption{\textbf{The equal-function test.} A wrong suggestion names Cedar as Alice's employer. (a) In the control input, Bob works at Maple. (b) In the false-witness input, he works at Cedar and thus matches the suggestion, although the question is about Alice. Maple and Cedar are both in France, so every person's country is the same in (a) and (b). (c) The false witness doubles the average rate of answers that follow the suggestion in 16 two-layer models ($g$ first, suggestion last, 2,000 updates; 4,096 pairs per model) and raises it from 57.1\% to 91.3\% in Qwen3-14B (hint before the question; 1,000 pairs). Thin lines show standard deviations within the two groups of models. \Cref{sec:task} defines the symbols and the settings in parentheses.}
\label{fig:overview}
\end{figure}

Our \textbf{equal-function test} isolates the effect of this match by comparing two inputs that differ only in a relation about an unqueried entity. The edit introduces a false witness while preserving the correct two-step answer for every entity, not just the one being queried. This is possible because different intermediate values can lead to the same final answer under $g$. We choose suggestions whose implied final answer is wrong. Across 16 two-layer models trained from different seeds and tested at the midpoint of training, adding the false witness doubles predictions following that wrong answer, from 20.1\% to 41.3\% (\cref{fig:overview}). These same models achieve 99.8\% mean accuracy in separate tests without suggestions (\cref{tab:phenomenon}), showing that accurate lookup in that setting can coexist with substantial sensitivity to an irrelevant match.

Our contributions are:
\begin{itemize}
\item \textbf{\textit{False witness} effect and \textit{equal-function test} diagnostic.} We identify a failure mode in which a true relation about another entity makes an incorrect suggestion more influential. Our paired test changes this match while preserving the entire two-step answer function, isolating sensitivity that ordinary accuracy measurements can miss. It provides a controlled way to test whether models distinguish supporting a suggestion from answering the query.
\item \textbf{A causal account of irrelevant retrieval.} Separate interventions on record matching and answer information show how an unqueried record gains influence and supplies its output. Patching the attention query can recover the correct answer or redirect the model to another entity's answer.
\item \looseness=-1 \textbf{Learning dynamics and information-access interventions.} We show that accurate lookup without suggestions emerges before resistance to incorrect suggestions, with substantial variation across models and input layouts. In matched training experiments, allowing the model to combine the two functions in its first attention layer raises accuracy under incorrect suggestions from 38.3\% to 98.9\%. A separate matched control shows that the early benefit depends on information from the current problem.
\item \textbf{False witnesses in pretrained LLMs.} The effect appears in all 12 LLMs of our main test, with the hint after or before the question (up to 47.4 points), and query and key interventions in two of them show the same roles as in our two-layer models.
\end{itemize}
\Cref{sec:related,app:related} compare these contributions with prior work on how models retrieve and combine facts, how models respond to false claims and irrelevant context, and how internal interventions reveal the computations behind these behaviors. \Cref{fig:related} summarizes these connections.

\section{Two-Step Lookups and the Equal-Function Test}
\vspace{-3pt}
\label{sec:task}
\paragraph{Task.}
Both functions act on $N=8$ symbols, which stand for people, companies, or countries: $f,g:[N]\to[N]$ with $[N]=\{0,\ldots,N-1\}$. We sample them independently and uniformly from all such functions, so several symbols can have the same output. For a queried entity $x$, the correct answer is $y=g(f(x))$. A suggestion $h$ proposes the value of $f(x)$. It is \textit{wrong} if $h\ne f(x)$, and following it gives $y_h=g(h)$. In the running example (\cref{fig:overview}), $x$ is Alice, $h$ is Cedar, $y$ is Japan, and $y_h$ is France.

The model reads each function as a table of eight tokens, in which the position stands for a symbol and the token for its output. We call the entry $i\mapsto f(i)$ the \textit{record} of entity $i$. The tables are followed by the question and, in some inputs, a suggestion, for example
\begin{equation*}
\bigl[\,g(0),\ldots,g(7),\;\;f(0),\ldots,f(7),\;\;x,\;t_2,\;h\,\bigr],
\end{equation*}
where the task token $t_2$ asks for $g(f(x))$. The model predicts the answer at the last token. During training, a quarter of the questions ask for $f(x)$ instead, half of the examples contain a suggestion, and 75\% of the suggestions are correct. The target is always the true answer, and every example has freshly sampled functions, so memorizing particular facts does not help. All test questions ask for $g(f(x))$ (\cref{app:specification} gives all details).

\paragraph{Models.}
We train transformers with two layers, the smallest depth that allows two successive lookups, for 4,000 updates. Attention is causal, so a position reads only itself and earlier positions, and the order of the tables matters. With \textit{$g$ first}, as in the input above, an $f$ record can read the $g$ table in layer one. With \textit{$f$ first}, it cannot. We also vary the last token. An input with a suggestion ends either in the suggestion $h$, as above (\textit{suggestion last}), or in the queried entity $x$ (\textit{entity last}). In both cases, an input without a suggestion ends in $a,t_2,x$, where the token $a$ marks the missing suggestion (\cref{tab:layouts} lists all endings). For each table order, we train 16 models with the suggestion last and eight with the entity last. Results are for the suggestion-last models unless stated otherwise.

\Cref{sec:phenomenon,sec:mechanism} study the models at the midpoint of training, after 2,000 updates, and \cref{sec:learning} follows them through training. At the midpoint, all 32 suggestion-last models have learned the task and answer more than 99\% of the questions without a suggestion correctly, but 23 of them still fail on most questions with a wrong one.

\paragraph{Equal-function test.}
Does a model use a record merely because it matches the suggestion? Adding such a record usually changes two things at once, the match and the two-step answer of the entity it describes, and either could affect the prediction. The \textit{equal-function test} separates them. In \cref{fig:overview}, Bob works at Maple in the control input and at Cedar in the false-witness input, and both companies are in France. In general, we choose an unqueried entity $j\ne x$ and a value $r\ne h$ with $g(r)=g(h)$. The control input has $f(j)=r$. The false-witness input replaces $f$ by $\bar f$, with $\bar f(j)=h$ and $\bar f(i)=f(i)$ for all other $i$. No other record has the value $h$ or $r$. Since $g(r)=g(h)$,
\begin{equation}
g(\bar f(i))=g(f(i))\quad\text{for every }i\in[N].
\label{eq:equal}
\end{equation}
\textit{The edit preserves the two-step answer of every entity, not only that of the queried one.} The question, the suggestion, and all other table entries stay the same as well. We require $y_h\ne y$, so following the suggestion is always an error.

We measure \textit{accuracy}, the fraction of answers equal to $y$, and \textit{suggestion following}, the fraction equal to $y_h$. The \textit{false-witness effect} is the increase in suggestion following from the control input to the false-witness input, in percentage points. For a model that relies only on the two-step answers, the question, and the suggestion, this effect is zero, whatever its accuracy.

\section{The False-Witness Effect}
\vspace{-3pt}
\label{sec:phenomenon}
A single irrelevant match makes models follow wrong suggestions far more often (\cref{tab:phenomenon}). With $g$ first, a false witness doubles suggestion following from 20.1\% to 41.3\% on average. Behind this average are two groups of models (\cref{fig:overview}c). Seven of the 16 still fail on most questions with a wrong suggestion. The false witness misleads them strongly and raises their suggestion following from 43.7\% to 90.2\%. The other nine have reached a later stage of learning (\cref{sec:learning}). They already reject most wrong suggestions, and a false witness raises their suggestion following by at most 9 points. With $f$ first, all 16 models are misled, by 15 to 65 points, and suggestion following rises from 58.2\% to 95.4\% on average. Yet all of these models answer more than 99\% of the questions without a suggestion correctly. \textit{Accuracy without a suggestion therefore does not reveal whether a model relies on the right record when a suggestion is present.}

\begin{table}[tbp]
\centering\fontsize{8.4}{10}\selectfont
\setlength{\tabcolsep}{5pt}
\renewcommand{\arraystretch}{1.02}
\caption{\textbf{Edits that add a match, and accuracy.} Only an unqueried record that matches the suggestion raises suggestion following strongly. Means over 16 suggestion-last models per table order at 2,000 updates. Each edit writes $h$ into one table entry, and its control writes another symbol there (\cref{app:tests}). Both tables use the same eight symbols, so $h$ can also appear in $g$.}
\label{tab:phenomenon}
\begin{tabular}{@{}llrr@{}}
\toprule
 & In the example & $f$ first & $g$ first\\
\midrule
\multicolumn{4}{@{}l}{\textit{Increase in suggestion following (points)}}\\
Record of $j$ matches $h$, no two-step answer changes & Bob moves from Maple to Cedar & 37.3 & 21.3\\
Record of $j$ matches $h$, the answer for $j$ may change & Bob moves from any company to Cedar & 52.7 & 31.0\\
Token $h$ appears in $g$, but no record matches it & Unused entry of $g$ becomes ``Cedar'' & 1.5 & 0.5\\
\midrule
\multicolumn{4}{@{}l}{\textit{Accuracy (\%)}}\\
Without a suggestion & Question alone & 99.8 & 99.8\\
With a wrong suggestion & ``Alice works at Cedar'' & 19.6 & 66.2\\
\bottomrule
\end{tabular}
\end{table}

Two further edits confirm that the match is responsible. First, we drop the constraint on $g$ and compare a record that matches the suggestion with the same record holding any other value. The queried answer is again unchanged, and the increase is even larger, 52.7 points with $f$ first and 31.0 with $g$ first. Second, we place the token $h$ in an unused entry of the $g$ table, where it matches no record. Suggestion following then increases by only 1.5 and 0.5 points. The effect thus comes from the relation $\bar f(j)=h$, not from a repeated token. It does not even require identical tokens: three models with $f$ first, trained with separate tokens for suggestions and table values, show effects of 32.8 to 45.8 points (\cref{app:tests}).

The effect also depends on the last token, where the answer is computed. The 16 models trained with the queried entity as the last token answer every question correctly at 2,000 updates, with or without a wrong suggestion, and none shows an effect. We now trace how the match enters the computation when the suggestion comes last.

\section{Attention Mechanism}
\begin{figure}[t]
\centering
\includegraphics[width=\linewidth]{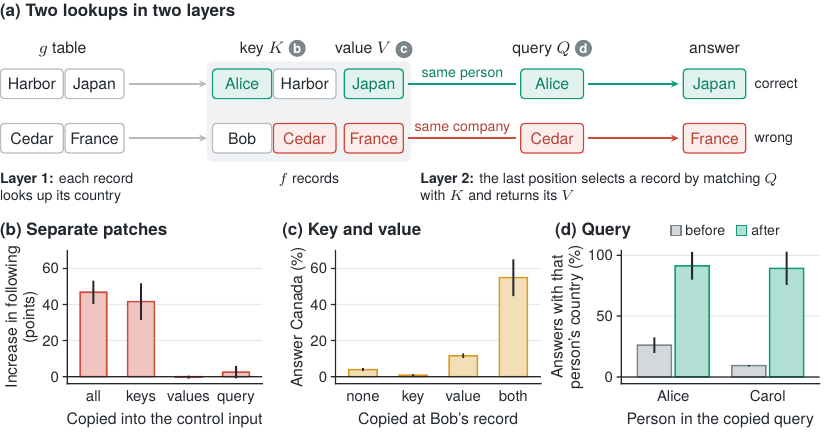}
\caption{\textbf{Queries, keys, and values.} (a) In layer one, each record looks up its country. In layer two, the last position can select a record by the queried person, which returns Alice's country, or by the suggested company, which returns Bob's. Circled letters mark the panels that test the role of each vector. (b) Copying only the keys of the $f$ records from the false-witness input into the control input has nearly the same effect as the false-witness input itself (all). (c) Bob's record supplies a third answer, Canada, mainly when a matching key and a value vector carrying Canada are copied together. (d) Replacing only the final query by that of a question without a suggestion, about Alice or Carol, makes the model answer for that person. Bars show means over the seven misled models with $g$ first at 2,000 updates, and lines show standard deviations (\cref{fig:patches} shows every model). 2,048 pairs per model in (b,c) and about 4,000 random examples in (d).}
\label{fig:mechanism}
\end{figure}

\vspace{-3pt}
\label{sec:mechanism}
The edited record belongs to an entity that the question does not mention. It can change the answer in two ways, through which records the model reads or through what it reads from them. We separate the two in the seven misled models with $g$ first, whose inputs allow a simple route (\cref{fig:mechanism}a). In layer one, each $f$ record looks up its value in the $g$ table, so that Alice's record comes to carry Japan and Bob's record France (tested in \cref{app:routes}). In layer two, the last position reads one of these records. It can select the record by \textit{person}, as the question requires, or by \textit{company}, as the suggestion invites. If the suggestion is correct, both selections give the right answer. With a false witness, selecting by company returns Bob's country.

\paragraph{Activation patching.}
Attention selects a record and reads from it with different vectors \citep{elhage2021mathematical}. The \textit{query} $Q$ of the last position is compared with the \textit{key} $K$ of each record, which sets how strongly the record is read. The records then pass on their \textit{value vectors} $V$ in proportion. We test the role of each vector by \textit{activation patching}: we run the model on one input, the \textit{recipient}, while replacing chosen vectors by those computed on another input, the \textit{donor} \citep{geiger2021causal,zhang2024patching,heimersheim2024patching}. All patches act on layer two and on all heads (\cref{app:interventions} gives the details).

\paragraph{Keys.}
The match acts through the keys. If we copy only the keys of the $f$ records from the false-witness input into the control input, suggestion following rises by 41.6 points, close to the 46.8 points of the false-witness input itself on the same pairs (\cref{fig:mechanism}b). Copying only the value vectors or only the final query changes it by $-0.3$ and 2.5 points. The value vectors cannot contribute much in this test, because Bob's country is France in both inputs.

\paragraph{Keys and values.}
To see whether the answer is read from Bob's record, we therefore let this record carry an answer that is neither the correct nor the suggested one. We take its value vector from a donor whose $g$ table places Maple and Cedar in a third country, Canada, and leaves Alice's answer unchanged. The matching key again comes from the false-witness input, and the recipient is the control input. The value vector alone makes the models answer Canada in 11.5\% of cases, and the key alone in 0.8\%. Together, they do so in 54.9\% (\cref{fig:mechanism}c). \textit{The key determines how strongly a record is read, and the value vector determines which answer it supplies.} Attention multiplies the two, and this product accounts for their joint effect (\cref{prop:attention-mixed}).

\paragraph{Queries.}
Keys and value vectors are what the records offer, and the query of the last position chooses among them. We replace only this query, now on random examples with a wrong suggestion, of which the models answer only 26.1\% correctly. Taken from the same question without a suggestion, where Alice herself is the last token, the query raises accuracy to 91.3\%. Taken from a question about a third person, Carol, it makes 89.3\% of the answers name Carol's country (\cref{fig:mechanism}d). \textit{The records hold the correct answer all along, and the suggestion misdirects the query that selects among them.}

\paragraph{Other table order.}
With $f$ first, records cannot store two-step answers in layer one, and patching them hardly matters. The match then acts through the keys of the $g$ table (19.8 points) and the final query (14.4 points), possibly because a company's $g$ entry first collects its employees (\cref{app:patch-orders}).

\section{Learning Dynamics}
\vspace{-3pt}
\label{sec:learning}
Selecting by company is a mistake, but a natural one for a model that does not yet use the queried entity when a suggestion is present. Consider an ideal observer, which always gives the most likely answer. It sees both tables and the suggestion but is unsure about the queried entity. Because suggestions are usually correct, an entity whose record matches $h$ is more likely to be the queried one, which makes $y_h$ a more likely answer. For an observer that knows the queried entity, the match has no influence (\cref{thm:query-sensitivity} gives the exact size of the effect). If models resemble this observer, the false-witness effect belongs to a stage of learning. It appears once a model can use the tables and disappears once the model also selects by the queried entity.

\begin{figure}[t]
\centering
\includegraphics[width=\linewidth]{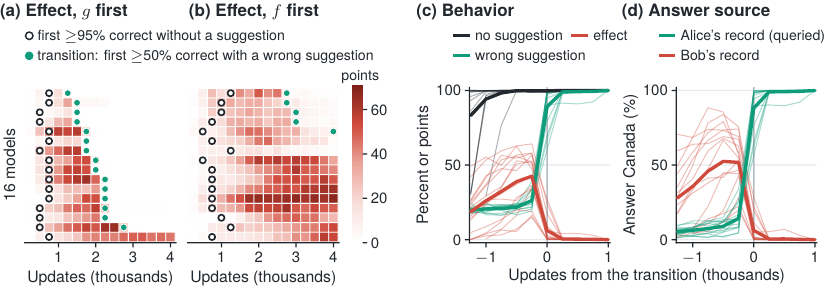}
\caption{\textbf{The false-witness effect during training.} (a,b) Effect in 16 models per table order, measured every 250 updates. Each row is a model, and rows are sorted by the time of the transition. The effect typically grows after a model has learned the task without suggestions (hollow circles: at least 95\% correct) and falls sharply at the transition, when the model learns to reject wrong ones (green dots). (c,d) The 15 $g$-first models with a transition, aligned at their green dots. (c) Accuracy with a wrong suggestion rises and the effect falls within a few hundred updates. (d) How often the model answers Canada, the third answer of \cref{fig:mechanism}c, if Bob's record supplies it (key and value vector copied) or Alice's record does (value vector copied). The model switches from Bob's record to Alice's. Thin lines show models, and thick lines show means.}
\label{fig:learning}
\end{figure}

\paragraph{Two stages.}
To test this, we evaluate all 32 suggestion-last models after every 250 updates (\cref{fig:learning}a,b). They first learn the task and only later, if at all, learn to resist wrong suggestions. Without a suggestion, each reaches 95\% accuracy within 1,250 updates. The effect peaks at 15 to 67 points, when each model answers at least 98.7\% of the questions without a suggestion correctly but at most 26.1\% of those with a wrong one.

With $g$ first, 15 of the 16 models leave this stage abruptly. We call the first evaluation at which a model answers at least half of the questions with a wrong suggestion correctly its \textit{transition}. It comes after 1,250 to 2,750 updates. Within the last 250 updates before it, the average accuracy with a wrong suggestion jumps from 26\% to 89\%, and the effect falls from 43 to 6 points (\cref{fig:learning}c). The remaining model still shows an effect of 43.5 points at 4,000 updates. With $f$ first, only five of the 16 models have a transition by then. Two others are close to it, with accuracies of 46 and 49\%, and their effects have already dropped below 2 points. The transition also explains the two groups of models in \cref{sec:phenomenon}: with $g$ first, nine models have passed it after 2,000 updates, and seven have not. \textit{The average effect at a given time thus mainly reflects how many models have already passed the transition.}

\paragraph{Role of the queried entity.}
At the transition, models start to use the queried entity despite the suggestion. To see this, we keep the tables and the suggestion of a false-witness input fixed and ask about each of the eight entities in turn. A model that ignores the queried entity gives the same answer to all eight questions. With $g$ first, this happens on 80\% of the inputs shortly before the transition and on 0.1\% shortly after it. Without a suggestion, it almost never happens in either stage (\cref{app:learning-checkpoints}). Patches reveal the same change inside the model (\cref{fig:learning}d). We let Bob's record supply the answer Canada, as in \cref{sec:mechanism}, or copy the same value vector to Alice's record instead (\cref{app:crossed}). Before the transition, the models answer Canada in 52\% of cases when Bob's record supplies it and in 14\% when Alice's record does. Afterwards, these rates are 0.5\% and 99\%. \textit{The models switch from the suggested company's record to that of the queried person.}

\paragraph{Reliability and layout.}
The ideal observer also suggests when the effect should be absent and when it should last. We train 48 more models with suggestions that are correct 12.5\% (chance level), 75\%, or 100\% of the time. In their inputs, the queried entity never comes last, even without a suggestion. The last token is either the suggestion (or its placeholder $a$) or a constant token (\cref{app:learning-reliability}). At chance level, suggestions carry no information, and a false witness has almost no effect. If suggestions are always correct in training, 11 of 16 models follow at least 99\% of the wrong ones even without a witness, which leaves no room for an effect. With a false witness, four of the other five follow 24.9 points more on average, and the fifth 8.0 points less.

With 75\% correct suggestions, the last token decides. If it is the suggestion, the effect is again a passing stage, although a weaker one than in the main models. If it is the constant token, the last position has to gather both the queried entity and the suggestion through attention. The eight models trained in this way do not learn to use the queried entity within 16,000 updates and answer only 42\% of the questions without a suggestion correctly. Their effect does not fade and ends at 70.8 points with $g$ first and 77.8 with $f$ first, compared with 85 points for an ideal observer that does not know the queried entity. Conversely, three models whose last position receives the queried entity directly show no effect (\cref{app:learning-sizes}). \textit{The effect lasts if a model never learns whom the question is about.}

\paragraph{Deeper and wider models.}
The two stages are not specific to two narrow layers. We train eight suggestion-last models for each table order and each of five sizes, with two to six layers and width 64 or 128, for up to 16,000 updates. In all ten settings, the mean effect rises to a peak of 16.8 to 30.5 points and then fades to within 1.2 points of zero (\cref{app:grid}). If the queried entity comes last, only four six-layer models show an effect of more than 10 points, and only for a short time.

\section{Information-Access Interventions}
\vspace{-3pt}
\label{sec:access}
Within 4,000 updates, most models with $g$ first leave the false-witness stage, whereas most models with $f$ first do not. Our mechanism singles out one difference between the two orders. With $g$ first, an $f$ record can read the $g$ table in layer one and store its own two-step answer, so the last position only has to select by person. We test whether access makes the difference by changing it during training.

\begin{figure}[t]
\centering
\includegraphics[width=\linewidth]{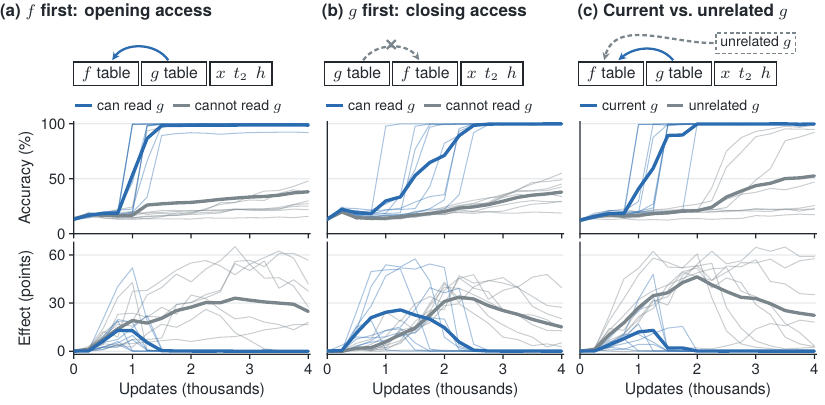}
\caption{\textbf{First-layer access to the $g$ table during training.} Accuracy with a wrong suggestion (top) and false-witness effect (bottom) for models whose $f$ records can (blue) or cannot (gray) read the current $g$ table in layer one. (a) With $f$ first, causal attention rules out this access, and opening it lets models resist wrong suggestions. (b) With $g$ first, causal attention allows it, and closing it has the opposite effect. (c) With $f$ first, models that read the current $g$ table in layer one resist wrong suggestions much earlier than models that read an unrelated one. Thin lines show the eight models per condition, and thick lines show means.}
\label{fig:access}
\end{figure}

\paragraph{Opening and closing access.}
With $f$ first, we open the layer-one connections from the $f$ records to the later $g$ table. With $g$ first, we close them. Each comparison trains eight pairs of models that share their initialization, training examples, and number of parameters. With opened access, average accuracy under wrong suggestions exceeds 98\% from 1,500 updates on and ends at 98.9\%, compared with 38.3\% without it (\cref{fig:access}a). Closing access lowers the final accuracy from above 99.9\% to 38.0\% (\cref{fig:access}b). The effect mirrors these changes. After 4,000 updates, it is 24.7 and 15.1 points without access and within 0.1 points of zero with it.

\paragraph{Current and unrelated tables.}
Access might help merely by adding connections. In eight further pairs of models with $f$ first, the $f$ records always read eight $g$ entries in layer one. In one condition, these entries come from the current $g$ table. In the other, they come from an unrelated table that is sampled independently. The input itself contains the current table in both conditions, so the task can always be solved. After 2,000 updates, accuracy with wrong suggestions is 99.8\% with the current table and 21.0\% with the unrelated one (\cref{fig:access}c). \textit{The early benefit comes from information about the current problem, not from the connections.}

After 4,000 updates, models with access answer by the intended route. When we copy the value vector of the queried record from an input with another $g$ table, more than 98\% of their answers follow it on average (\cref{app:routes}). Access is not strictly necessary, however. Three of the eight models with unrelated tables still exceed 90\% accuracy by 4,000 updates and read the answer from the $g$ table in layer two instead. \textit{First-layer access thus shapes which route a model learns and when.}

\section{False Witnesses in Pretrained LLMs}
\vspace{-3pt}
\label{sec:llm}
The two-layer models were trained on this task. We now apply the same test to 12 instruction-tuned LLMs with 1.5 to 14 billion parameters, without any training on the task. Each prompt writes the tables as sentences, with eight records such as ``Bob works at Maple.'' and eight locations such as ``Maple is located in France.'' It then asks ``In which country is Alice's employer located?'' and states the wrong suggestion as a hint, ``Hint: Alice works at Cedar.'', before or after the question (\cref{app:llm-protocol} shows a full prompt). Without a hint, the models answer 68.3 to 99.7\% of the questions correctly. As before, an equal-function pair differs in one record of another person, and no correct answer changes.

\begin{figure}[t]
\centering
\includegraphics[width=\linewidth]{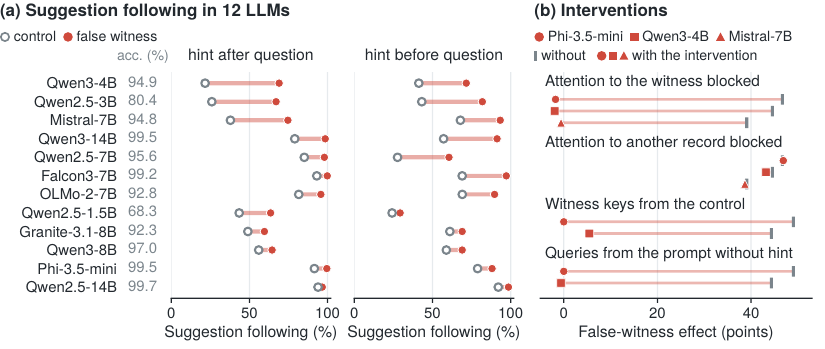}
\caption{\textbf{False witnesses in pretrained LLMs.} (a) A false witness raises suggestion following in all 12 models, with the hint after or before the question. Gray numbers give the accuracy without a hint, and models are sorted by their larger effect. 2,000 pairs per setting (1,000 for Granite, Falcon3, and the 14B models). (b) Effect without (gray ticks) and with an intervention inside the model (red markers), for prompts that give a large effect. Interventions on the witness record or on the queries after the hint remove most or all of the effect, and blocking attention to another record does not. 512 pairs per model.}
\label{fig:llm}
\end{figure}

\paragraph{Behavior.}
The false witness misleads every model (\cref{fig:llm}a). It raises suggestion following in all 24 combinations of model and hint position, by 2.7 to 47.4 points, and each increase is significant after correction for the 24 tests. High accuracy does not protect a model. Qwen3-14B answers 99.5\% of the questions correctly without a hint, yet the witness raises its following of the wrong hint from 57.1\% to 91.3\%. Small effects often mean that little is left to add, as in Phi-3.5-mini, which follows 91.6\% of the wrong hints even without a witness. Placing the question after the hint does not remove the effect, unlike in the two-layer models that end in the queried entity. The prompt still ends in ``Answer:'' and not in the queried person.

The size of the effect depends on the wording. If the hint reads ``I think Alice works at Cedar.'', for example, it ranges from $-3.2$ points in Qwen3-14B to 49.6 points in Phi-3.5-mini (\cref{app:llm-main}). The effect stays positive in all settings when the prompt warns that the hint may be wrong, when the model writes its answer freely, and when the facts are embedded in running text (\cref{app:llm-controls}).

\begin{figure}[t]
\centering
\includegraphics[width=\linewidth]{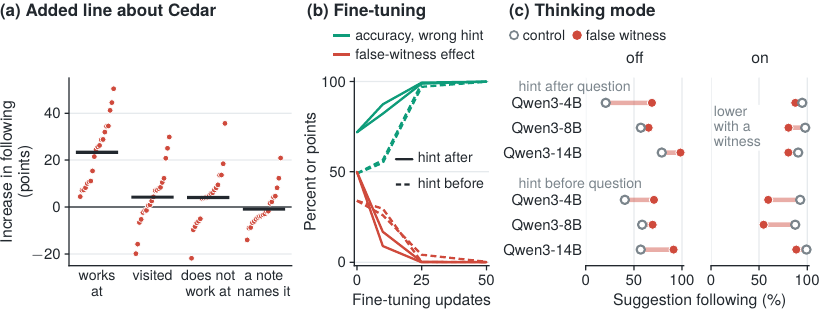}
\caption{\textbf{Matching relation, fine-tuning, and thinking mode.} (a) Increase in suggestion following when one line about the suggested company Cedar is added. The first three lines are records about a new person, Dana, and are compared with ``Dana works at'' another company. The last is a note outside the records and is compared with the same note about another company. Dots show 20 settings of eight LLMs, and bars show means. (b) Fine-tuning Qwen3-4B on the task removes the effect as accuracy with wrong hints rises. Two runs, each tested with the hint after (solid) and before the question (dashed). (c) With thinking mode on, Qwen3 models follow most wrong hints already in the control prompt, and a false witness lowers this rate.}
\label{fig:llm-more}
\end{figure}

\paragraph{Matching relation.}
A false witness also repeats the name of the suggested company. To separate the relation from the name, we add one line about a new person, Dana, and compare lines that name Cedar with lines that name another company (\cref{fig:llm-more}a). ``Dana works at Cedar'' raises suggestion following in all 20 settings we tested, by 23.3 points on average. ``Dana visited Cedar'' and ``Dana does not work at Cedar'' raise it less in every setting, by only 4.2 and 4.1 points on average, and sometimes even lower it. A note that Cedar was founded in 1998 changes it by $-0.9$ points. \textit{Only a record that states the suggested relation misleads consistently, and a repeated name does not suffice.}

\paragraph{Mechanism.}
In LLMs, too, the witness acts through keys and queries (\cref{fig:llm}b). We test this in three models, with prompts that give a large effect. Blocking attention to the witness record brings the effect to within 2.0 points of zero in all three, whereas blocking another record hardly changes it. In two of them, we also patch keys, queries, and value vectors separately. Giving the witness record the keys it has in the control prompt lowers the effect from 49.0 to 0.0 points in Phi-3.5-mini and from 44.3 to 5.5 points in Qwen3-4B. Taking the queries after the hint from a prompt without a hint removes the effect as well. If these queries come from a question about another person, at least 99\% of the answers name that person's country. Value vectors are less separable here than in the two-layer models. Replacing those of the witness record also removes the effect, mostly in the first four layers, where they still shape the keys of later layers (\cref{app:llm-mech}).

\paragraph{Fine-tuning and reasoning.}
Opening access as in \cref{sec:access} tests the mechanism but is no remedy, since it requires knowing where each table is. A little training on the task, in contrast, removes the effect in Qwen3-4B. Within 25 updates of LoRA fine-tuning, which trains low-rank changes of the weights, it falls from 50.0 to at most 0.2 points with the hint after the question and from 34.0 to at most 4.1 points with the hint before it (\cref{fig:llm-more}b). Prompting is less reliable. If the prompt first asks for Alice's employer, the effect falls in seven of nine settings, but mostly because the models then follow more hints even without a witness (\cref{app:llm-ft}).

Reasoning before the answer does not protect the three Qwen3 models we tested from wrong hints (\cref{fig:llm-more}c). In thinking mode, more than nine of ten reasoning traces quote Alice's record, yet the models follow more than 87\% of the wrong hints even without a witness, compared with 21 to 79\% otherwise. The witness then lowers this rate by 7 to 33 points, and some traces take the matching record as a sign that the hint confuses two people. Even so, more than half of the answers follow the wrong hint in every setting (\cref{app:llm-thinking}).

\section{Related Work}
\vspace{-3pt}
\label{sec:related}
\paragraph{Entity binding and retrieval.}
Several studies explain how transformers keep facts about different entities apart and retrieve the right one. They identify vectors that bind entities to attributes \citep{feng2024binding,dai2024binding}, separate the processing of a request from the retrieval of an answer \citep{variengien2025look}, and describe how positional and lexical cues are combined to locate an entity \citep{gurarieh2026mixing}. Closest to our mechanism, queries have been shown to match an address and to read a separate payload, in LLMs that track beliefs \citep{prakash2026lookbacks} and in a two-layer transformer \citep{hoenig2026additive}. These studies change internal vectors to redirect retrieval to another entity. We show that a plausible input can do the same. A suggestion that matches another entity's record is enough.

\paragraph{Misleading context.}
Irrelevant sentences, false premises, and stated opinions can all change a model's answer \citep{jia2017adversarial,shi2023distracted,yuan2024whispers,perez2023evaluations,wei2023sycophancy}. In such tests, the misleading text is false or its irrelevance is a matter of judgment. A false witness is true, and the random functions make its irrelevance exact. As in metamorphic testing \citep{xie2011metamorphic}, we compare two inputs whose correct outputs are known to be equal, so that no reference to the correct answer is needed to detect the failure.

\paragraph{Composition and learning.}
Work on two-step reasoning locates intermediate results in the network \citep{guo2025twohop}, which can come too late for the second step \citep{biran2024hopping}, and studies of training trace how models move from shortcuts to systematic algorithms \citep{geirhos2020shortcut,nanda2023grokking,wu2025binding}. We find a stage in which composition already works, while the choice of the entity still follows a shortcut. \Cref{app:related} discusses further work, and \cref{app:database} describes false witnesses in the language of databases.

\section{Discussion}
\vspace{-3pt}
\label{sec:discussion}
A false witness is a true fact, and the model retrieves it correctly. The error lies in whose fact it is. Our experiments separate two abilities that accuracy without misleading suggestions does not distinguish: looking up facts, and deciding whose facts answer the question. Our two-layer models acquire the first early and the second later or not at all, and pretrained LLMs can answer almost every question without a hint while still lacking the second.

\paragraph{Conditions for the effect.}
Two conditions decide whether a false witness matters. The first is \textit{what the selecting query knows about the queried entity}. An ideal observer that knows this entity ignores the match (\cref{thm:query-sensitivity}). Accordingly, our two-layer models show no effect when the input ends in the queried entity, or when this entity has a direct connection to the last position (\cref{app:learning-sizes}). When the last position has to gather the queried entity through attention, as with a constant last token and in LLMs, it can pick up the suggestion instead. The second condition is the \textit{stage of learning}. A model that cannot look up the records yet has no use for a match. Four small LLMs that answer at most 31\% of the questions without a hint indeed show effects of at most 3.8 points (\cref{app:llm-main}). At the other end, a witness does not mislead a model that has learned to reject wrong suggestions.

\paragraph{Uses and open questions.}
The equal-function test needs only pairs of inputs, not access to activations. It can be adapted wherever facts about several entities share a context, such as linked records, retrieved passages, or tool outputs. One writes two contexts that differ in whether an unrelated fact matches a wrong suggestion while the answers to all questions of interest stay the same. Such pairs could also serve as training data that rewards equal answers on both inputs. Our tests cover two-step questions with explicit records and a single suggestion, where relevance is exact. In ordinary documents, relevance is a matter of degree, and applying the test requires deciding which answers must stay fixed. The thinking models raise a further question. They usually find the right record and side with the hint nevertheless, so finding a record and trusting it over a suggestion may be separate steps.

Checking that a retrieved fact is true would not catch a false witness. One must also check whom the fact is about.

\FloatBarrier

\subsection*{AI use statement}
We used generative AI tools to help refine hypotheses, design and implement experiments, generate synthetic data, analyze and interpret results, search the literature, prepare figures, draft parts of the text, and edit the paper, including the proofs. We have reviewed all AI-assisted work and checked the reported numbers against the raw outputs. We take full responsibility for the final content.

\subsection*{Ethics statement}
All experiments use synthetic data. No human participants or personal data are involved.

\subsection*{Reproducibility statement}
Code is available at \repolink. \Cref{app:specification} specifies the task, the models, and their training. \Cref{app:tests,app:interventions} define the tests and the interventions, \cref{app:learning} covers the further training experiments, and \cref{app:llm} those with LLMs.

\subsubsection*{Acknowledgments}
This research is supported by the Singapore Ministry of Education Academic Research Fund Tier 1 (T1 251RES2509) and Tier 2 (MOE-T2EP50224-0007 and MOE-T2EP20225-0012)%
.

\begingroup \renewcommand{\bibfont}{\fontsize{9}{10.1}\selectfont} \setlength{\bibsep}{.5pt plus .4pt}
\nocite{yan2026hsg,yan2027powering,liu2027deadexperts}

\endgroup

\clearpage
\appendix
\setlength{\intextsep}{9pt plus 2pt minus 2pt}
\setlength{\floatsep}{10pt plus 2pt minus 2pt}
\setlength{\textfloatsep}{10pt plus 2pt minus 2pt}
\raggedbottom
\etocdepthtag.toc{appendix}
\begingroup
\etocsettagdepth{main}{none}
\etocsettagdepth{appendix}{subsection}
\etocsettocdepth{subsection}
\etocsettocstyle{\section*{Appendix contents}}{}
\etocstandardlines
\hypersetup{linktoc=all}
\fontsize{9}{10.5}\selectfont
\setlength{\parskip}{0pt}
\makeatletter
\renewcommand*{\l@section}[2]{\addvspace{2pt}\@dottedtocline{1}{0em}{2em}{\bfseries #1}{\bfseries #2}}
\renewcommand*{\l@subsection}[2]{\@dottedtocline{2}{2em}{3em}{#1}{#2}}
\makeatother
\tableofcontents
\endgroup
\clearpage

\section{Further Related Work}
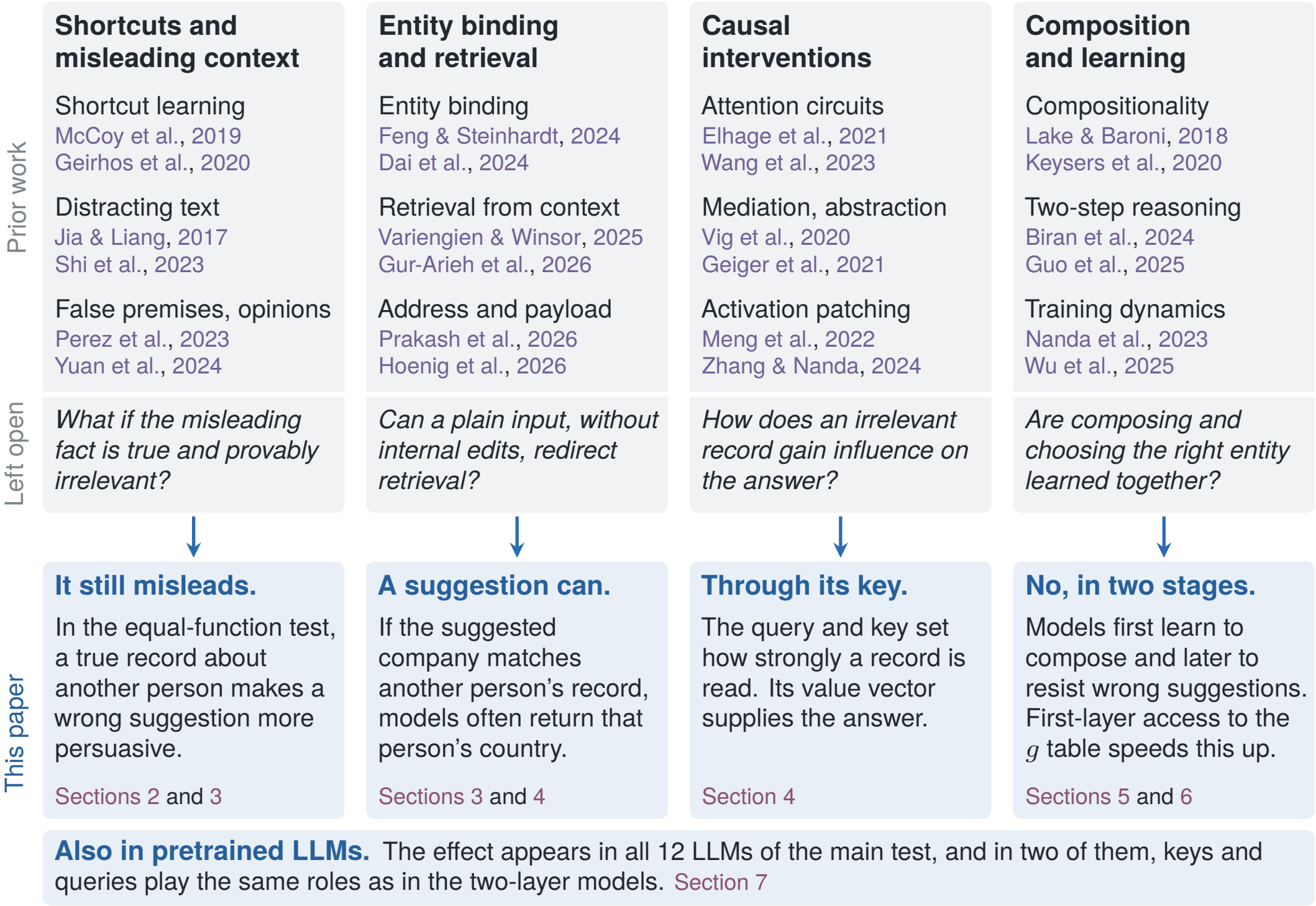
\begin{figure}[!htb]
\centering
\begingroup
\definecolor{fwink}{HTML}{22282E}\definecolor{fwgray}{HTML}{7B858C}\definecolor{fwlight}{HTML}{E6EAED}\definecolor{fwblue}{HTML}{2B6CB0}\colorlet{fwblued}{fwblue!88!black}
\newcommand{\rwfont}[2]{\fontencoding{T1}\fontfamily{qhv}\fontsize{#1}{#2}\selectfont\hyphenpenalty=10000\exhyphenpenalty=10000}
\newcommand{\rwtext}{\rwfont{7.6}{9.2}}\newcommand{\rwsmall}{\rwfont{6.8}{8.2}}\newcommand{\rwtitle}{\rwfont{8.2}{9.8}\bfseries}
\newcommand{\rww}{3.21}%
\newcommand{\rwtopic}[3]{#1\\[-.4pt]{\rwsmall\citealp{#2}}\\[-1pt]{\rwsmall\citealp{#3}}\\[4.6pt]}
\newcommand{\rwcolumn}[7]{\begin{scope}[shift={(#1,0)}]
  \fill[fwlight!60,rounded corners=2.5pt] (0,0) rectangle (\rww,-5.44);
  \draw[white,line width=1.6pt] (0,-4.18) -- (\rww,-4.18);
  \node[rw,font=\rwtitle] at (.13,-.14) {#2};
  \node[rw] at (.13,-1) {#3};
  \node[rw,font=\rwtext\itshape] at (.13,-4.34) {#4};
  \draw[fwblue,line width=1pt,-{Stealth[length=4.6pt,width=4.4pt]}] (\rww/2,-5.48) -- (\rww/2,-5.92);
  \fill[fwblue!11,rounded corners=2.5pt] (0,-5.96) rectangle (\rww,-8.7);
  \node[rw,text=fwblued,font=\rwtitle] at (.13,-6.1) {#5};
  \node[rw] at (.13,-6.55) {#6};
  \node[rw,anchor=base west,font=\rwsmall] at (.13,-8.54) {#7};
\end{scope}}
\begin{tikzpicture}[x=1cm,y=1cm,
  rw/.style={anchor=north west,inner sep=0pt,outer sep=0pt,align=flush left,text width=2.98cm,text=fwink,font=\rwtext},
  side/.style={rotate=90,inner sep=0pt,outer sep=0pt,text=fwgray,font=\rwtext}]
  \useasboundingbox (0,0) rectangle (13.97,-9.5);
  \node[side] at (.15,-2.09) {Prior work}; \node[side] at (.15,-4.81) {Left open}; \node[side,text=fwblued] at (.15,-7.79) {This paper};
  \rwcolumn{.43}{Shortcuts and\\misleading context}
    {\rwtopic{Shortcut learning}{mccoy2019heuristics}{geirhos2020shortcut}\rwtopic{Distracting text}{jia2017adversarial}{shi2023distracted}\rwtopic{False premises, opinions}{perez2023evaluations}{yuan2024whispers}}
    {What if the misleading fact is true and provably irrelevant?}
    {It still misleads.}{In the equal-function test, a true record about another person makes a wrong suggestion more persuasive.}{\cref{sec:task,sec:phenomenon}}
  \rwcolumn{3.873}{Entity binding\\and retrieval}
    {\rwtopic{Entity binding}{feng2024binding}{dai2024binding}\rwtopic{Retrieval from context}{variengien2025look}{gurarieh2026mixing}\rwtopic{Address and payload}{prakash2026lookbacks}{hoenig2026additive}}
    {Can a plain input, without internal edits, redirect retrieval?}
    {A suggestion can.}{If the suggested company matches another person's record, models often return that person's country.}{\cref{sec:phenomenon,sec:mechanism}}
  \rwcolumn{7.317}{Causal\\interventions}
    {\rwtopic{Attention circuits}{elhage2021mathematical}{wang2023ioi}\rwtopic{Mediation, abstraction}{vig2020gender}{geiger2021causal}\rwtopic{Activation patching}{meng2022locating}{zhang2024patching}}
    {How does an irrelevant record gain influence on the answer?}
    {Through its key.}{The query and key set how strongly a record is read. Its value vector supplies the answer.}{\cref{sec:mechanism}}
  \rwcolumn{10.76}{Composition\\and learning}
    {\rwtopic{Compositionality}{lake2018systematic}{keysers2020compositional}\rwtopic{Two-step reasoning}{biran2024hopping}{guo2025twohop}\rwtopic{Training dynamics}{nanda2023grokking}{wu2025binding}}
    {Are composing and choosing the right entity learned together?}
    {No, in two stages.}{Models first learn to compose and later to resist wrong suggestions. First-layer access to the $g$ table speeds this up.}{\cref{sec:learning,sec:access}}
  \fill[fwblue!11,rounded corners=2.5pt] (.43,-8.82) rectangle (13.97,-9.62);
  \node[rw,anchor=west,text width=13.28cm] at (.56,-9.22) {{\color{fwblued}\rwtitle Also in pretrained LLMs.}\enspace The effect appears in all 12 LLMs of the main test, and in two of them, keys and queries play the same roles as in the two-layer models. {\rwsmall\cref{sec:llm}}};
\end{tikzpicture}
\endgroup
\caption{\textbf{Prior work, the questions it leaves open, and our answers.} The listed studies are examples.}
\label{fig:related}
\end{figure}

\label[appendix]{app:related}
\Cref{sec:related} discusses the work closest to ours. This appendix adds further studies from four lines of work, and \cref{fig:related} gives an overview.

\paragraph{Shortcuts and misleading context.}
Shortcut learning describes models that rely on regularities which predict the target in training but are not part of the intended computation \citep{geirhos2020shortcut}, such as annotation artifacts and syntactic heuristics \citep{gururangan2018artifacts,mccoy2019heuristics}. In question answering, distractors, shortcuts around the intended reasoning steps, irrelevant sentences, and the position of the evidence change answers \citep{jia2017adversarial,jiang2019avoiding,shi2023distracted,liu2024middle}. Facts in the prompt can also conflict with facts stored in the model, whose storage and recall have been traced to specific components \citep{geva2021memories,geva2023recall}, or rest on false premises that the model fails to correct \citep{longpre2021conflicts,yuan2024whispers,chen2026knowing}. Work on sycophancy, inverse scaling, biased explanations, and prompt injection shows further ways in which suggestions and instructions steer outputs \citep{perez2023evaluations,wei2023sycophancy,mckenzie2023inverse,turpin2023unfaithful,perez2022ignore}. In our task, a suggestion is a cue of this kind. The false witness adds a third party, a true record about somebody else that makes the cue more persuasive, and the random tables make its irrelevance exact.

\paragraph{Entity binding and retrieval.}
Binding research asks how models keep the attributes of different entities apart. \citet{feng2024binding} identify binding vectors through interventions, and \citet{dai2024binding} analyze how pairs of entities and attributes are represented. Related work follows entities through changing situations in discourse and in games \citep{li2021meaning,li2023world,kim2023tracking}. For retrieval from context, \citet{variengien2025look} separate the processing of a request from the lookup, and \citet{gurarieh2026mixing} explain how models combine positional, lexical, and reflexive mechanisms. \citet{prakash2026lookbacks} describe lookbacks, in which a pointer in the query matches an address and retrieves its payload, and \citet{oh2026rebinding} identify a circuit that updates bindings during retrieval. In a two-layer transformer, \citet{hoenig2026additive} find an address that adds up entity and relation, a separate payload, and patches of the address that redirect retrieval to a distractor. In these terms, a suggestion offers a second address, the company, next to the person. \textit{A false witness makes this second address exist and lead to another person's payload.}

\paragraph{Causal interventions.}
Mechanistic interpretability explains behavior through internal representations and computations \citep{olah2018building,olah2020circuits}. Its analysis of attention separates the match between query and key from the transport of value vectors \citep{elhage2021mathematical}. Induction, the identification of indirect objects, and numerical comparison show how components implement algorithms \citep{olsson2022induction,wang2023ioi,hanna2023greater}, and automated circuit discovery and sparse autoencoders extend the analysis to larger models and learned features \citep{conmy2023automated,bricken2023monosemanticity,templeton2024scaling,marks2025sparse}. Causal mediation, causal abstraction, and causal scrubbing connect activations to behavior and to hypotheses about higher-level computations \citep{vig2020gender,meng2022locating,geiger2021causal,geiger2024alignments,chan2022scrubbing}. Following the recommendations for activation patching \citep{zhang2024patching,heimersheim2024patching}, we state the pair of inputs, the patched location, and the measured outcome for every patch. Our crossed patches take the key and the value vector from two different donor inputs and thereby separate the relation that selects a record from the answer that the record supplies.

\paragraph{Composition and learning.}
Benchmarks for systematic generalization ask whether models recombine what they have learned \citep{lake2018systematic,keysers2020compositional,bahdanau2019systematic}, and relational inductive biases build such structure into architectures \citep{battaglia2018relational,yan2025classifying}. For transformers, studies of two-step questions locate intermediate results \citep{biran2024hopping,guo2025twohop}, and theoretical work describes how depth, attention windows, and additional tokens organize computations with several steps \citep{liu2023shortcuts,sanford2024parallel,merrill2024chain,chen2027cone}. Analyses of training follow the emergence of algorithms \citep{nanda2023grokking}. Closest to our training experiments, \citet{wu2025binding} observe a transition from shallow heuristics to the systematic dereferencing of variables. We find a transition within retrieval, from selecting by the suggestion to selecting by the queried entity, and relate it to the reliability of suggestions and to the information that a layer can access.

\FloatBarrier
\section{A Database View of False Witnesses}
\label[appendix]{app:database}
In the language of databases, a false witness is a correct row that is selected by the wrong column. This appendix makes the statement precise, and \cref{tab:database} connects it to the experiments.

\paragraph{Join and selection.}
The functions $f$ and $g$ are two tables in the relational model \citep{codd1970relational}, one with the columns person and company, the other with the columns company and country. Two operations answer the question about Alice. A \textit{join} combines the rows that agree on the company, which links every person to a country. A \textit{selection} then keeps Alice's row:
\begin{quote}\small
\begin{verbatim}
SELECT g.country
FROM f JOIN g ON f.company = g.company
WHERE f.person = 'Alice';
\end{verbatim}
\end{quote}
Only the last line depends on the question. A database can therefore compute the join first and keep its result, a \textit{materialized view}, for later queries \citep{selinger1979access,goldstein2001optimizing}. Our models with $g$ first can proceed in the same order. Layer one links every record to its country, and layer two selects a record.

\paragraph{Selection by the wrong column.}
The suggestion ``Alice works at Cedar'' invites a different last line, \verb|WHERE f.company = 'Cedar'|. In the running example, the two selections return
\begin{center}\small
\begin{tabular}{@{}lll@{}}
\toprule
 & Control (Bob works at Maple) & False witness (Bob works at Cedar)\\
\midrule
Select the person Alice & Japan & Japan\\
Select the company Cedar & no row & France\\
\bottomrule
\end{tabular}
\end{center}
The false witness leaves the intended selection unchanged and turns the other one from empty into a wrong answer. This holds in general. Every record with $f(i)=h$ is linked to the country $g(h)$, so selecting by company returns the suggested answer whenever a match exists, however many records match and whoever the question is about.

\paragraph{Equal projections.}
By \cref{eq:equal}, the control and the false-witness input agree on all pairs $(i,g(f(i)))$. These pairs form the \textit{projection} of the joined table to person and country, without the company. \textit{No query that selects by person and returns a country can tell the two inputs apart.} A model whose answer differs between them must still use the company when it selects.

\begin{table}[!htb]
\centering\fontsize{8}{9.8}\selectfont
\setlength{\tabcolsep}{5pt}
\caption{\textbf{Database terms, the task, and the experiments.} The third column describes models with $g$ first.}
\label{tab:database}
\begin{tabular}{@{}>{\raggedright\arraybackslash}p{.17\linewidth}>{\raggedright\arraybackslash}p{.22\linewidth}>{\raggedright\arraybackslash}p{.265\linewidth}>{\raggedright\arraybackslash}p{.26\linewidth}@{}}
\toprule
Database & Task & Model & Experiment\\
\midrule
Join & A person's company is linked to its country & In layer one, each $f$ record reads the $g$ table & Opening and closing this access (\cref{sec:access})\\
\addlinespace
Selection by person & The question about Alice & The final query matches the key of Alice's record & Queries from inputs without a suggestion (\cref{fig:mechanism}d)\\
\addlinespace
Selection by company & The suggestion ``Alice works at Cedar'' & The final query matches keys that carry Cedar & Keys from the false-witness input (\cref{fig:mechanism}b)\\
\addlinespace
Returned column & The country & The value vector of the selected record & Value vectors that carry a third country (\cref{fig:mechanism}c)\\
\addlinespace
Projection to person and country & Bob moves between two companies in France & All two-step answers stay the same & Equal-function test (\cref{sec:phenomenon})\\
\bottomrule
\end{tabular}
\end{table}

\FloatBarrier
\section{Task, Models, and Training}
\label[appendix]{app:specification}
This appendix specifies the experiments with small transformers in \cref{sec:task,sec:phenomenon,sec:mechanism,sec:learning,sec:access}. It covers the inputs, the model and its training, the choice of the main configuration, the groups of models, and the changes of attention in \cref{sec:access}.

\subsection{Inputs}
\label[appendix]{app:input-encoding}
\paragraph{Sampling.}
Each example draws two functions $f,g:[N]\to[N]$ and an entity $x$ independently and uniformly. A two-step question asks for $g(f(x))$ and a one-step question for $f(x)$, and the target is always the true answer. A suggestion, if present, equals $f(x)$ with probability $\alpha$ and is otherwise uniform over the other $N-1$ symbols. We call $\alpha$ the \textit{reliability} of suggestions. The main setting is $N=8$ and $\alpha=3/4$. In training, 75\% of the questions have two steps, and half of the examples contain a suggestion. All test questions have two steps. A wrong suggestion can still lead to the correct answer, because two companies can be in the same country. This happens in about 12\% of the random test examples. We keep these examples when we measure accuracy and exclude them when we measure suggestion following.

\paragraph{Encoding.}
A table is written as the list of its $N$ values, and the position of a token tells which symbol it belongs to. For $N=8$, an input has 19 tokens, 16 for the two tables and three for the question. The vocabulary consists of the eight symbols, the task tokens $t_1$ for $f(x)$ and $t_2$ for $g(f(x))$, and a token $a$ that takes the place of a missing suggestion. One layout adds a constant token $c$ as the 20th token. \Cref{tab:layouts} lists the endings of the inputs. In the two main layouts, an input without a suggestion always ends in the queried entity, so removing the suggestion can also move this entity. The two layouts with fixed positions, used in \cref{app:learning-reliability}, keep all other tokens in place.

\begin{table}[!htb]
\centering\fontsize{8}{9.8}\selectfont
\setlength{\tabcolsep}{8pt}
\caption{\textbf{Endings of the inputs.} The tables come first. The task token $t$ is $t_1$ or $t_2$, $a$ marks a missing suggestion, and $c$ is a constant token.}
\label{tab:layouts}
\begin{tabular}{@{}llll@{}}
\toprule
Layout & With a suggestion & Without & Used in\\
\midrule
Suggestion last & $x\;\;t\;\;h$ & $a\;\;t\;\;x$ & \cref{sec:phenomenon,sec:mechanism,sec:learning,sec:access} and \cref{app:learning-sizes,app:grid}\\
Entity last & $h\;\;t\;\;x$ & $a\;\;t\;\;x$ & \cref{sec:phenomenon,sec:learning} and \cref{app:grid}\\
Suggestion last, fixed positions & $x\;\;t\;\;h$ & $x\;\;t\;\;a$ & \cref{sec:learning} and \cref{app:learning-reliability}\\
Constant token last, fixed positions & $x\;\;t\;\;h\;\;c$ & $x\;\;t\;\;a\;\;c$ & \cref{sec:learning} and \cref{app:learning-reliability}\\
\bottomrule
\end{tabular}
\end{table}

\subsection{Model and Training}
The transformer has two pre-normalized layers of width 64 with four attention heads, an MLP of width 128 with GELU activations, learned position embeddings initialized with standard deviation 0.02, and no dropout. All other parameters use the default initialization of PyTorch, and all linear layers have bias terms. A final layer normalization and a linear layer map the state of the last position to scores for the $N$ possible answers, and the prediction is the answer with the highest score. We minimize the cross-entropy with AdamW \citep{loshchilov2019adamw}, using a constant learning rate of 0.003, weight decay 0.01 on all parameters, momentum parameters 0.9 and 0.999, batches of 128 examples, and gradients clipped to norm 1. Every example is freshly sampled, so 4,000 updates use 512,000 examples. Models trained in the same setting differ in their random initialization and in their training examples.

\subsection{Main Configuration}
\Cref{tab:configuration} explains the choice of the main configuration and lists the other values that we tested. \textit{The false-witness effect appears at every depth, width, and number of symbols among them.}

\begin{table}[!htb]
\centering\fontsize{8}{9.8}\selectfont
\setlength{\tabcolsep}{5pt}
\caption{\textbf{Main configuration.}}
\label{tab:configuration}
\begin{tabular}{@{}>{\raggedright\arraybackslash}p{.17\linewidth}>{\raggedright\arraybackslash}p{.115\linewidth}>{\raggedright\arraybackslash}p{.41\linewidth}>{\raggedright\arraybackslash}p{.225\linewidth}@{}}
\toprule
Setting & Value & Reason & Also tested\\
\midrule
Layers & 2 & Smallest depth that allows two successive lookups & 3, 4, 6 (\cref{app:learning-sizes,app:grid})\\
\addlinespace
Symbols $N$ & 8 & Chance accuracy is only 12.5\%, and inputs stay short & 6, 10 (\cref{app:learning-sizes})\\
\addlinespace
Width and learning rate & 64, 0.003 & Small, and every model learns the task without suggestions & 80, 128; 0.001 (\cref{app:learning-sizes,app:grid})\\
\addlinespace
Reliability of suggestions & 75\% & Suggestions are useful, but following them blindly is not optimal & 12.5\%, 100\% (\cref{app:learning-reliability})\\
\addlinespace
Length of training & 4,000 updates & All suggestion-last models learn to answer without suggestions within 1,250 updates, and 15 of 16 with $g$ first learn to reject wrong ones within 2,750 & up to 16,000 updates (\cref{app:learning-reliability,app:grid})\\
\addlinespace
Time of the analysis & 2,000 updates & Midpoint of training. By then, all 32 suggestion-last models answer more than 99\% of the questions without a suggestion, but 23 of them fail on most questions with a wrong one & every 250 updates (\cref{app:learning-checkpoints})\\
\bottomrule
\end{tabular}
\end{table}

\subsection{Groups of Models}
\label[appendix]{app:groups}
\Cref{tab:groups} lists all small transformers in the paper. Models that we compare directly, such as those with open and closed access, share their initialization and all training examples, so that they differ only in the factor of interest. Each group is tested on one fixed set of inputs, usually 4,096 random examples for accuracy and 4,096 equal-function pairs for the false-witness effect. The experiments on reliability use 2,048 pairs, and \cref{tab:variants} states its own numbers. Averages give all models of a group equal weight.

\begin{table}[!htb]
\centering\fontsize{8}{9.8}\selectfont
\setlength{\tabcolsep}{6pt}
\caption{\textbf{Groups of small transformers.} The last factor in each product is the number of initializations.}
\label{tab:groups}
\begin{tabular}{@{}llrl@{}}
\toprule
Group & Models & Updates & Used in\\
\midrule
Main models, suggestion last: table order & $2\times16=32$ & 4,000 & \cref{sec:phenomenon,sec:mechanism,sec:learning}\\
Main models, entity last: table order & $2\times8=16$ & 4,000 & \cref{sec:phenomenon}\\
Reliability: order, layout, reliability & $2\times2\times3\times4=48$ & 4,000 or 16,000 & \cref{sec:learning} and \cref{app:learning-reliability}\\
Depth and width: size, order, last token & $5\times2\times2\times8=160$ & 8,000 or 16,000 & \cref{sec:learning} and \cref{app:grid}\\
Access: table order, access & $2\times2\times8=32$ & 4,000 & \cref{fig:access}a,b\\
Access: current or unrelated table & $2\times8=16$ & 4,000 & \cref{fig:access}c\\
Variations of the model and of $N$ & $9\times3=27$ & 2,000 or 4,000 & \cref{app:tests,app:learning-sizes}\\
\bottomrule
\end{tabular}
\end{table}

\subsection{First-Layer Access}
\label[appendix]{app:access-masks}
\paragraph{Opening and closing access.}
With causal attention, position $i$ reads position $j$ if $j\le i$. The interventions in \cref{fig:access}a,b change only whether the eight $f$ positions can read the eight $g$ positions in layer one. With $f$ first, opening access adds these 64 connections. With $g$ first, closing access removes them. All other connections, including those in layer two, stay causal. The tables still cannot read the question or the suggestion, which follow them.

\paragraph{Current and unrelated tables.}
In \cref{fig:access}c, $f$ comes first and access is open in both conditions. We change only the keys and value vectors that the $f$ positions receive from the $g$ positions in layer one. They are computed from the current $g$ table in one condition and from an independently sampled table $\tilde g$ in the other. The table $\tilde g$ is embedded at the $g$ positions and passes through the same normalization and the same key and value matrices as the current table. It is drawn anew for every example, and the two inputs of a test pair receive the same one. Everything else is computed from the current input, which still contains the current $g$ table, so the task can be solved in both conditions. \textit{The two conditions agree in their connections, parameters, inputs, and targets and differ only in whether the added messages concern the current problem.}

\FloatBarrier
\section{Behavioral Tests}
\label[appendix]{app:tests}
This appendix defines the false-witness effect and the three edits that \cref{tab:phenomenon} compares, shows the effect in every model, and describes the models with separate tokens for suggestions.

\subsection{Measures}
Consider $n$ pairs of inputs. For pair $e$, let $z_e$ and $\bar z_e$ be a model's answers to the control and the false-witness input, and let $y_{h,e}$ be the suggested answer $g(h)$, which is the same in both. The false-witness effect, in percentage points, is
\begin{equation}
\frac{100}{n}\sum_{e=1}^{n}\Bigl(\mathbf 1\bigl[\bar z_e=y_{h,e}\bigr]-\mathbf 1\bigl[z_e=y_{h,e}\bigr]\Bigr).
\label{eq:delta}
\end{equation}
The suggested answer is always wrong, so the effect cannot exceed the error rate on the false-witness inputs. It is small for a model that rejects most wrong suggestions, and also for one that already follows most of them in the control, where little is left to add. \textit{An effect near zero therefore has to be read together with the accuracy under wrong suggestions.}

\subsection{Three Edits}
All three edits keep the question, the suggestion $h$, the correct answer $y$, and the suggested answer $y_h\ne y$.

\paragraph{Equal-function pairs.}
We draw two different values $r$ and $h$ and two different entities $x$ and $j$. The records of all entities other than $j$ receive values other than $r$ and $h$. Setting $f(j)=r$ gives the control, and $\bar f(j)=h$ gives the false-witness input. The table $g$ is drawn uniformly. We then set $g(r)$ to $g(h)$ and $g(f(x))$ to a random value other than $g(h)$. The smallest example has three symbols, $g=(0,1,1)$, $x=0$, and $h=2$. The tables $f=(0,1,0)$ and $\bar f=(0,2,0)$ then both have the two-step answers $(0,1,0)$, but only $\bar f$ contains a record with the value 2.

\paragraph{Same record, any value.}
This edit drops the condition $g(r)=g(h)$. We draw $f$ without the value $h$, choose $j\ne x$, and compare $f(j)=h$ with $f(j)=r$ for a random $r\ne h$. The two-step answer of $j$ can now differ between the inputs, but the answer to the question cannot. Of 4,096 examples, 3,600 have $y_h\ne y$.

\paragraph{Symbol in the $g$ table.}
A false witness also adds a copy of the token $h$ to the input. To test the copy alone, we use a company $s\ne h$ for which nobody works, so that its entry in the $g$ table affects no two-step answer. The edited input has $g(s)=h$, and its control has another symbol in this place. No record matches $h$ in either input. Such an entry exists, together with $y_h\ne y$, in 3,385 of the 4,096 examples.

\paragraph{Results over time.}
\Cref{tab:edits} extends \cref{tab:phenomenon} to the end of training. Both edits that create a match keep a substantial mean effect at 4,000 updates with $f$ first and a small one with $g$ first, where 15 of the 16 models have learned to reject wrong suggestions. The symbol alone changes suggestion following by less than four points in every single model. The 16 entity-last models answer every test question correctly after 2,000 updates, with and without a wrong suggestion, and thus show no effect.

\begin{table}[!htb]
\centering
\caption{\textbf{Increase in suggestion following (points) after three edits.} Means over the 16 suggestion-last models per table order after 2,000 and 4,000 updates.}
\label{tab:edits}
\begingroup\fontsize{8}{9.6}\selectfont\setlength{\tabcolsep}{6pt}
\begin{tabular}{@{}lrrrr@{}}
\toprule
& \multicolumn{2}{c}{$f$ first} & \multicolumn{2}{c}{$g$ first}\\
\cmidrule(lr){2-3}\cmidrule(l){4-5}
Edit & 2,000 & 4,000 & 2,000 & 4,000\\
\midrule
Record of $j$ matches $h$, no two-step answer changes (equal-function test) & 37.3 & 28.6 & 21.3 & 2.7\\
Record of $j$ matches $h$, the answer for $j$ may change & 52.7 & 39.1 & 31.0 & 4.4\\
Token $h$ appears in $g$, but no record matches it & 1.5 & 0.8 & 0.5 & 0.0\\
\bottomrule
\end{tabular}\endgroup

\end{table}

\subsection{Results for Each Model}
\begin{figure}[!htb]
\centering
\includegraphics{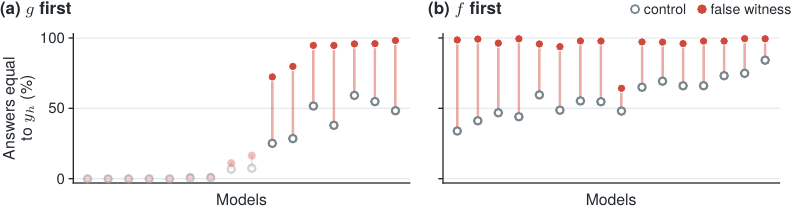}
\caption{\textbf{Suggestion following in every suggestion-last model after 2,000 updates.} Models are sorted by their accuracy with a wrong suggestion, which is highest on the left. Pale circles mark the models that already answer most of these questions correctly. 4,096 pairs per model.}
\label{fig:models}
\end{figure}

\label[appendix]{app:each-model}
\Cref{fig:models} shows suggestion following in each of the 32 suggestion-last models after 2,000 updates. We call a model \textit{misled} if it answers fewer than half of the questions with a wrong suggestion correctly. With $g$ first, this separates two distinct groups. The seven misled models answer at most 40\% of these questions correctly, and a false witness raises their suggestion following by 36 to 57 points. The other nine answer at least 79\% correctly, and their suggestion following rises only from 1.8\% to 3.4\% on average. With $f$ first, all 16 models are misled and answer at most 23\% of these questions correctly.

\subsection{Separate Tokens for Suggestions}
In the main experiments, a suggestion and the record that matches it contain the same token. The effect does not depend on this. In three models with $f$ first, suggestions have eight tokens and embeddings of their own. A match then relates two different tokens, and a model can learn only from the data that they denote the same symbol. After 2,000 updates, the effects are 32.8, 45.8, and 37.0 points, similar to the mean of 37.3 points in the main models. \textit{Models respond to the relation between the suggestion and a record, not to a repeated token.}

\section{Activation Patching}
\label[appendix]{app:interventions}
This appendix specifies the patches in \cref{fig:mechanism} and supports three further statements of the main text. With $f$ first, the effect runs through the $g$ table (\cref{app:patch-orders}). With $g$ first, the records carry their two-step answers, and first-layer access determines where a model reads the answer (\cref{app:routes}).

\subsection{Patched Vectors}
\label[appendix]{app:patch-vectors}
All patches act on layer two. Each attention head $m$ maps the normalized state of every position $i$ to a key $k_i^{(m)}$ and a value vector $v_i^{(m)}$, and the state of the last position to a query $q^{(m)}$. The attention weights and the output at the last position are
\begin{equation}
\gamma_i^{(m)}=\frac{\exp\bigl(q^{(m)}\cdot k_i^{(m)}/\sqrt d\bigr)}{\sum_l\exp\bigl(q^{(m)}\cdot k_l^{(m)}/\sqrt d\bigr)},
\qquad
T=\sum_m\Bigl(\sum_i\gamma_i^{(m)}v_i^{(m)}\Bigr)W_O^{(m)},
\label{eq:attention}
\end{equation}
where $d=16$ is the width of a head, $W_O^{(m)}$ is its output matrix, and the sums over positions run over the whole input (we omit the constant bias of the output). The output $T$ is added to the state of the last position, which then passes through the MLP and the answer layer. A patch replaces the keys, the value vectors, or the query of all four heads at the named positions by those that the same model computes on the donor input. All other vectors remain those of the recipient. \textit{A patch thus measures what one role contributes while the others are held fixed}, and the effects of separate patches need not add up.

\subsection{Separate Patches in Both Table Orders}
\begin{figure}[!htb]
\centering
\includegraphics{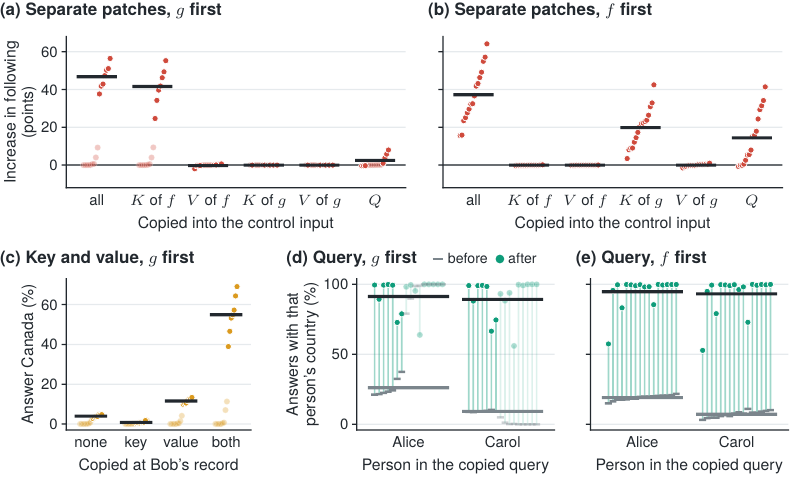}
\caption{\textbf{Patches in every suggestion-last model after 2,000 updates.} (a,b) Increase in suggestion following when the named layer-two vectors are copied from the false-witness input into the control input ($K$ keys, $V$ value vectors, and $Q$ final query; all: the false-witness input itself). (c) How often a model answers Canada when the key, the value vector, or both are copied at Bob's record. (d,e) How often it names the country of Alice or Carol before and after its final query is replaced by that of a question about this person. Pale dots mark the models that already reject most wrong suggestions, and long bars show means over the others, the misled models of \cref{app:each-model}. 2,048 pairs per model in (a) to (c).}
\label{fig:patches}
\end{figure}

\label[appendix]{app:patch-orders}
\Cref{fig:patches}a,b repeats the test of \cref{fig:mechanism}b for all vectors, both table orders, and every model. With $g$ first, the keys of the $f$ records account for most of the effect. With $f$ first, copying these keys or the value vectors of the $f$ records changes suggestion following by less than 0.1 points on average. Instead, the keys of the $g$ table raise suggestion following by 19.8 points and the final query by 14.4 points, compared with 37.2 points for the full edit.

A possible explanation is that the two tables exchange their roles. With $f$ first, a position of the $g$ table can read all $f$ records in layer one and collect who works at its company. The last position can then select a company by its employees, and Cedar has one only with the false witness. \textit{In both orders, the match changes where the last position reads and hardly what the value vectors carry.}

\subsection{Crossed Patches of Keys and Value Vectors}
\label[appendix]{app:crossed}
\Cref{fig:mechanism}c combines a key and a value vector from two different donors. The recipient is a control input $(f,g)$ with $f(j)=r$ and $g(r)=g(h)=y_h$. The key donor is the false-witness input $(\bar f,g)$. The donor of the value vector is $(f,\hat g)$, where $\hat g$ agrees with $g$ except that $\hat g(r)=\hat g(h)=\hat y$ for a third answer $\hat y$, drawn at random from the symbols other than $y$ and $y_h$. No other record has the value $r$ or $h$, so this donor changes only the two-step answer of $j$, and the correct answer remains $y$. Without a patch, the seven misled models with $g$ first answer $\hat y$ in only 3.9\% of the cases.

Let $p_0$, $p_K$, $p_V$, and $p_{KV}$ be the percentages of answers $\hat y$ when we copy nothing, the key, the value vector, or both at the record of $j$. The interaction
\begin{equation}
I=p_{KV}-p_K-p_V+p_0
\label{eq:interaction}
\end{equation}
is the part of the joint effect that the separate effects do not explain. At 2,000 updates, it averages 46.5 points in the seven misled models, with values from 28.1 to 60.8, and does not exceed 8 points in the other nine (\cref{fig:patches}c). At 4,000 updates, a single one of these 16 models still shows the false-witness effect, and it is also the only one with an interaction (34.7 points).

As a reference, we copy the same value vector to the record of the queried entity $x$. At 2,000 updates, the misled models then answer $\hat y$ in only 15.4\% of the cases, but the other nine do so in 96.0\%. \textit{The same content is used or ignored depending on the record that carries it, and the preferred record changes from the suggested company's to the queried person's during training} (\cref{fig:learning}d).

\subsection{Query Patches}
\label[appendix]{app:query-patches}
The recipients in \cref{fig:mechanism}d are random examples with a wrong suggestion, not equal-function pairs. The donor contains the same tables and asks the same question without a suggestion, so its last token is the queried entity instead of $h$. A second donor asks, also without a suggestion, about a third person, Carol, who is drawn at random among those whose answer differs from both $y$ and $y_h$. Such a person exists in 4,046 of 4,096 examples, and we use only these. The tables come before the question, so all their keys and value vectors are the same in the recipient and in both donors. We copy only the final query, and the state to which the attention output is added remains that of the recipient. Any change of the answer is therefore due to the query. The patch works in both table orders (\cref{tab:query}). At 4,000 updates, when many models no longer need it, it lowers accuracy in eight of the 32 models, at most from 100\% to 60.9\%.

\begin{table}[!htb]
\centering
\caption{\textbf{Query patches in both table orders.} Answers to inputs with a wrong suggestion, without a patch and with the final query of a question without a suggestion. The first two columns give the percentage of correct answers, and the third gives the percentage that name Carol's country. Means over 16 models per order.}
\label{tab:query}
\begingroup\fontsize{8}{9.6}\selectfont\setlength{\tabcolsep}{6pt}
\begin{tabular}{@{}lrrrrrr@{}}
\toprule
& \multicolumn{3}{c}{2,000 updates} & \multicolumn{3}{c}{4,000 updates}\\
\cmidrule(lr){2-4}\cmidrule(l){5-7}
Table order & \shortstack{No\\patch} & \shortstack{Query for\\Alice} & \shortstack{Query for\\Carol} & \shortstack{No\\patch} & \shortstack{Query for\\Alice} & \shortstack{Query for\\Carol}\\
\midrule
$g$ first & 65.6 & 93.5 & 91.0 & 95.1 & 95.9 & 94.6\\
$f$ first & 19.0 & 94.7 & 93.2 & 45.8 & 96.6 & 93.8\\
\bottomrule
\end{tabular}\endgroup

\end{table}

\subsection{Source of the Answer and First-Layer Access}
\label[appendix]{app:routes}
In the route of \cref{fig:mechanism}a, the $f$ records carry their two-step answers into layer two. We test this for the models of \cref{sec:access}. Those with causal attention are trained like the main models. The donor has the same $f$ table, question, and suggestion but another random $g$ table. We copy layer-two value vectors from the donor at selected positions and ask how often the model gives the answer that is correct under the donor's table. We use 780 examples in which the correct and the suggested answers under both tables are four different ones.

\begin{table}[!htb]
\centering
\caption{\textbf{Source of the answer.} Percentage of answers that follow the donor's table when the layer-two value vector of the queried $f$ record or those of all eight $g$ positions are copied, after 2,000 and 4,000 updates. The accuracy with a wrong suggestion is measured after 4,000 updates without a patch. Means over eight models per row.}
\label{tab:routes}
\begingroup\fontsize{8}{9.6}\selectfont\setlength{\tabcolsep}{8pt}
\begin{tabular}{@{}lrrrrr@{}}
\toprule
& & \multicolumn{4}{c}{Value vectors copied at}\\
\cmidrule(l){3-6}
& & \multicolumn{2}{c}{queried $f$ record} & \multicolumn{2}{c}{$g$ table}\\
\cmidrule(lr){3-4}\cmidrule(l){5-6}
First-layer access of the $f$ records & \shortstack{Accuracy, wrong\\suggestion} & 2,000 & 4,000 & 2,000 & 4,000\\
\midrule
$g$ first, access (causal) & 99.9 & 63.4 & 99.8 & 2.9 & 0.0\\
$g$ first, access closed & 38.0 & 2.9 & 5.6 & 11.6 & 29.3\\
$f$ first, no access (causal) & 38.3 & 1.8 & 3.8 & 20.4 & 31.5\\
$f$ first, access opened & 98.9 & 98.5 & 98.6 & 0.1 & 0.2\\
$f$ first, current table & 99.9 & 99.8 & 99.8 & 0.0 & 0.0\\
$f$ first, unrelated table & 52.7 & 3.0 & 2.6 & 12.5 & 47.5\\
\bottomrule
\end{tabular}\endgroup

\end{table}

\Cref{tab:routes} shows two routes. Models whose $f$ records can read the current $g$ table end up with the intended route. After 4,000 updates, the value vector of the queried record alone determines more than 98\% of their answers on average. At 2,000 updates, this rate is only 63.4\% in the ordinary models with $g$ first, because some of them still select by the suggestion.

Without this access, the $f$ records contain nothing about the current $g$ table, so copying their value vectors cannot change the answer. The rates of 1.8 to 5.6\% in these rows are the same without a patch. Yet four models of this kind answer more than 90\% of the questions with a wrong suggestion correctly after 4,000 updates, three with unrelated tables and one with $f$ first and causal attention. In these four, copying the value vectors of the $g$ positions changes 91.2 to 99.9\% of the answers accordingly. \textit{Accurate models thus read the answer from different places, and first-layer access decides which route they learn.}

\FloatBarrier
\section{Ideal Observer and Attention Decomposition}
\label[appendix]{app:theory}
This appendix proves the two formal statements used in the main text. \Cref{thm:query-sensitivity} gives the influence of a false witness on an ideal observer that is unsure about the queried entity (\cref{sec:learning,sec:discussion}). \Cref{prop:attention-mixed} separates the interaction of keys and value vectors in attention from interactions that arise later in the network (\cref{sec:mechanism}).

\subsection{Observer with Partial Knowledge of the Queried Entity}
\label[appendix]{app:observer}
\paragraph{Setting.}
Let $N\ge3$. The functions $f,g:[N]\to[N]$ and the queried entity $X$ are independent and uniform, and the answer is $Y=g(f(X))$. The suggestion $h$ equals $f(X)$ with probability $\alpha$ and is otherwise uniform over the other $N-1$ symbols, with $1/N\le\alpha<1$. The observer sees $f$, $g$, $h$, and a cue $B$ about the queried entity. The cue depends only on $X$, possibly at random. We write
\begin{equation*}
\eta_i=\Pr(X=i\mid B)
\end{equation*}
for the observer's belief that the question is about entity $i$, before it uses the suggestion. A complete cue puts the whole belief on one entity, and an uninformative cue gives $\eta_i=1/N$.

\paragraph{Posterior.}
If the question is about $i$, the suggestion $h$ has probability $\alpha$ when $f(i)=h$ and $(1-\alpha)/(N-1)$ otherwise. A match therefore multiplies the belief in $i$ by $1+\lambda$ relative to entities without a match, where
\begin{equation*}
\lambda=\frac{N\alpha-1}{1-\alpha}
\end{equation*}
grows with the reliability of suggestions and vanishes at chance level, $\alpha=1/N$. For any answer $y$, let $\pi_y=\sum_i\eta_i\,\mathbf 1[g(f(i))=y]$ be the belief in $y$ without the suggestion, and let $\omega=\sum_i\eta_i\,\mathbf 1[f(i)=h]$ be the belief that the record of the queried entity matches it. Every matching record leads to the answer $y_h=g(h)$, so Bayes' rule gives
\begin{equation}
p(y\mid f)=\frac{\pi_y+\lambda\,\omega\,\mathbf 1[y=y_h]}{1+\lambda\,\omega},
\label{eq:cue-posterior}
\end{equation}
where we omit the dependence on $g$, $h$, and $B$. The suggestion thus adds weight to a single answer, $y_h$, and the added weight $\lambda\omega$ is proportional to the belief $\omega$ in a matching record. With $N=8$, $\alpha=3/4$, and an uninformative cue, $\lambda=20$. If Bob moves to Cedar and nobody else is linked to France, the observer's belief in France rises from $1/8$ to $3/4$. The following theorem gives this increase in general and its largest value over all pairs in which, as in our test, the suggestion can lead to a wrong answer.

\begin{fwtheorem}[Influence of a false witness on an ideal observer]
\label{thm:query-sensitivity}
Consider an equal-function pair that changes $f(j)=r$ to $\bar f(j)=h$, with $r\ne h$ and $g(r)=g(h)=y_h$. The observer's belief in the suggested answer increases by
\begin{equation}
p(y_h\mid\bar f)-p(y_h\mid f)=\frac{\lambda\,\eta_j\,(1-\pi_{y_h})}{(1+\lambda\omega)\,(1+\lambda\omega+\lambda\eta_j)},
\label{eq:cue-edit}
\end{equation}
where $\pi_{y_h}$ and $\omega$ are computed from $f$. For given beliefs $\eta$, the largest increase over all pairs in which the suggestion may be wrong, that is, some entity $x\ne j$ with $\eta_x>0$ has an answer other than $y_h$, is
\begin{equation}
\max_j\,\frac{\lambda\,\eta_j\,(1-\eta_j)}{1+\lambda\,\eta_j}.
\label{eq:cue-sharp}
\end{equation}
For $\alpha>1/N$, this maximum is zero if and only if the observer knows the queried entity, that is, $\eta_i=1$ for some $i$.
\end{fwtheorem}
\begin{proof}
The edit changes no two-step answer, so $\pi_y$ stays the same for every $y$, and it increases $\omega$ by $\eta_j$. By \cref{eq:cue-posterior}, $1-p(y_h\mid f)=(1-\pi_{y_h})/(1+\lambda\omega)$. Subtracting the same expression with $\omega+\eta_j$ in place of $\omega$ gives \cref{eq:cue-edit}, whose right-hand side does not increase if $\pi_{y_h}$ or $\omega$ grows. Since the answer of $j$ is $y_h$, we have $\pi_{y_h}\ge\eta_j$, and $\omega\ge0$. The increase is therefore at most $\lambda\eta_j(1-\eta_j)/(1+\lambda\eta_j)$. If $0<\eta_j<1$, this bound is attained when all other records share a value $u\notin\{r,h\}$ with $g(u)\ne y_h$, because then $\pi_{y_h}=\eta_j$ and $\omega=0$. If no $\eta_j$ lies strictly between 0 and 1, one entity has the whole belief, all pairs under consideration have $\eta_j=0$, and both the increase and \cref{eq:cue-sharp} are zero. For $\alpha>1/N$, we have $\lambda>0$. Each term in \cref{eq:cue-sharp} then vanishes exactly when $\eta_j\in\{0,1\}$, and all terms vanish exactly when one entity has the whole belief.
\end{proof}

\paragraph{Consequences.}
The increase vanishes if $\eta_j=0$. \textit{Bob's record influences only an observer that considers it possible that the question is about Bob.} Three cases matter for \cref{sec:learning}. First, an observer that knows the queried entity ignores the false witness. Second, if suggestions are correct only at chance level, then $\lambda=0$ and no observer is influenced. Third, for an uninformative cue with $N=8$ and $\alpha=3/4$, the largest increase is $5/8$, and any match gives $y_h$ a probability of at least $3/4$. If such an observer gives the most likely answer, it follows the suggestion whenever a record matches it. \Cref{app:learning-reliability} compares it with trained models.

\subsection{Interaction of Keys and Value Vectors}
\label[appendix]{app:attention-mixed}
The crossed patches in \cref{fig:mechanism}c show an interaction of key and value vector in the answers. It could arise in attention, where a changed weight multiplies a changed value vector, or in the MLP, the final normalization, and the choice of the highest score, which are not linear. For example, the attention outputs 0, 1, 1, and 2 for no patch, the key, the value vector, and both have no interaction, but a later computation $\Phi(t)=t^2$ turns them into 0, 1, 1, and 4, which do. The following decomposition separates the two sources.

We keep the final query and all unpatched vectors fixed and use the notation of \cref{eq:attention}. Let $\bar\gamma_j^{(m)}$ be the attention weight of record $j$ after its key is replaced by that of the false-witness input, and let $\hat v_j^{(m)}$ be its value vector in the donor $(f,\hat g)$. Let $T_0$, $T_K$, $T_V$, and $T_{KV}$ be the attention output with no patch, with the key, with the value vector, and with both.

\begin{fwproposition}[Two sources of the interaction]
\label{prop:attention-mixed}
The interaction in the attention output is
\begin{equation}
T_{KV}-T_K-T_V+T_0=\sum_m\bigl(\bar\gamma_j^{(m)}-\gamma_j^{(m)}\bigr)\bigl(\hat v_j^{(m)}-v_j^{(m)}\bigr)W_O^{(m)}.
\label{eq:attention-mixed}
\end{equation}
Let $T_+=T_K+T_V-T_0$ combine the two separate changes without this product. Every outcome $\Phi$ computed from the attention output satisfies
\begin{equation}
\begin{aligned}
&\Phi(T_{KV})-\Phi(T_K)-\Phi(T_V)+\Phi(T_0)\\
&\qquad=\underbrace{\Phi(T_{KV})-\Phi(T_+)}_{\text{product in attention}}
+\;\underbrace{\Phi(T_+)-\Phi(T_K)-\Phi(T_V)+\Phi(T_0)}_{\text{later computation}}.
\end{aligned}
\label{eq:attention-decomposition}
\end{equation}
\end{fwproposition}
\begin{proof}
Replacing $v_j^{(m)}$ by $\hat v_j^{(m)}$ adds $\sum_m\gamma_j^{(m)}(\hat v_j^{(m)}-v_j^{(m)})W_O^{(m)}$ to the output with the original key and $\sum_m\bar\gamma_j^{(m)}(\hat v_j^{(m)}-v_j^{(m)})W_O^{(m)}$ with the replaced key. The difference between these two terms is \cref{eq:attention-mixed}. Adding and subtracting $\Phi(T_+)$ gives \cref{eq:attention-decomposition}.
\end{proof}

We take $\Phi$ to be the indicator that the model answers $\hat y$ and average over the 2,048 pairs. For the seven misled models with $g$ first at 2,000 updates, the rate of these answers is 54.9\% with $T_{KV}$ and 4.8\% with $T_+$. The product in attention thus contributes 50.1 points on average and at least 31 points in each model. This is slightly more than the whole interaction of 46.5 points in \cref{eq:interaction}, so later computation does not add to it. \textit{The matching key changes the weight of Bob's record, and the product of this change with the new value vector is what brings the answer Canada to the output.}

\FloatBarrier
\section{Learning in Further Settings}
\label[appendix]{app:learning}
This appendix supports \cref{sec:learning}. It shows all evaluations of the 32 suggestion-last models (\cref{app:learning-checkpoints}) and varies the reliability of suggestions (\cref{app:learning-reliability}), the model and the number of symbols (\cref{app:learning-sizes}), and depth and width (\cref{app:grid}). \textit{Across these settings, the effect fades when models learn to use the queried entity despite a suggestion, and it persists when they do not.}

\subsection{All Evaluations of the Suggestion-Last Models}
\begin{figure}[!htb]
\centering
\includegraphics{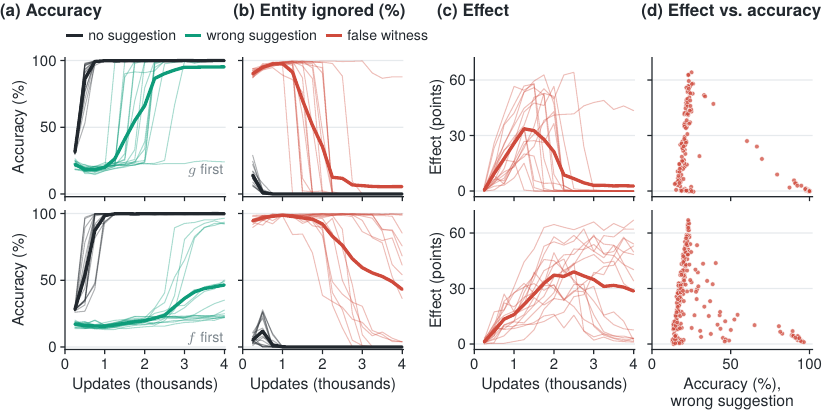}
\caption{\textbf{All evaluations of the 32 suggestion-last models.} (a) Accuracy without a suggestion and with a wrong one. (b) Percentage of inputs on which a model gives the same answer whichever of the eight entities the question is about, without a suggestion and with a false witness. (c) False-witness effect. (d) Effect against the accuracy with a wrong suggestion, one dot per model and evaluation. Thin lines show models, and thick lines show means.}
\label{fig:checkpoints}
\end{figure}

\label[appendix]{app:learning-checkpoints}
\Cref{fig:checkpoints} shows the 32 models of \cref{fig:learning} at all 16 evaluations. We make two observations.

\paragraph{Use of the queried entity.}
Once the models have learned the task, they ignore the queried entity only when a suggestion is present. We keep the tables and the suggestion of an input fixed, ask about each of the eight entities in turn, and record how often a model gives the same answer to all eight questions (\cref{fig:checkpoints}b). A model that uses the queried entity hardly ever does so. Without a suggestion, this happens on less than 0.1\% of the inputs in every model from 1,000 updates on. With a false witness, it happens on 92\% of the inputs at the peak of a model's effect, on average. With $g$ first, this rate falls from 80\% to 0.1\% within the 500 updates around the transition. During the false-witness stage, the models thus behave like the observer of \cref{thm:query-sensitivity} that does not know the queried entity, although they answer questions without a suggestion almost perfectly.

\paragraph{Effect and accuracy.}
The effect is large only while the accuracy with wrong suggestions is low. Below 30\% accuracy, the mean effect is 26.3 points with $g$ first and 29.8 points with $f$ first (\cref{fig:checkpoints}d). At 90\% accuracy or more, the means are 0.3 and 2.6 points, and no effect exceeds 5.8 points.

\subsection{Suggestion Reliability}
\begin{figure}[!htb]
\centering
\includegraphics{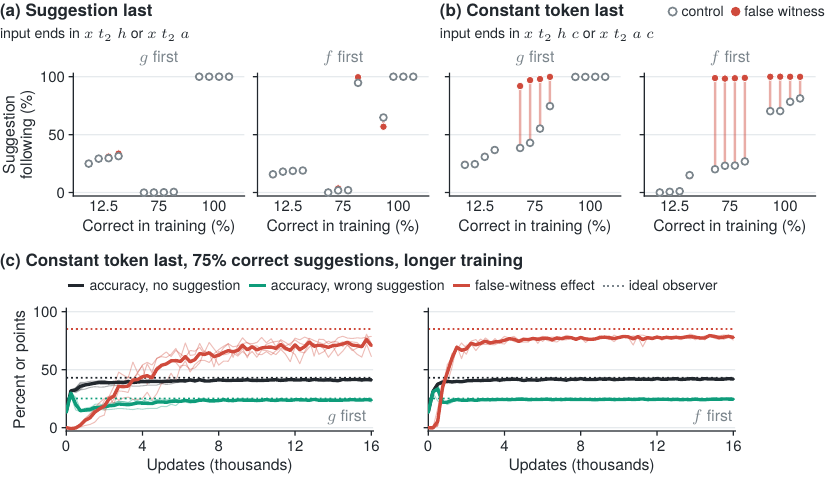}
\caption{\textbf{Reliability of suggestions.} (a,b) Suggestion following in the control and the false-witness input after 4,000 updates, one pair of circles per model. (c) The eight models with a constant last token and 75\% correct suggestions, trained for 16,000 updates. Their accuracy and effect approach those of an ideal observer that sees the tables and the suggestion but does not know the queried entity (dotted lines of the same colors). Thin lines show models, and thick lines show means.}
\label{fig:reliability}
\end{figure}

\label[appendix]{app:learning-reliability}
How a model treats suggestions should depend on how often they are correct in training. We train 48 models, four for each combination of three reliabilities, two table orders, and the two layouts with fixed positions in \cref{tab:layouts}. Models with the same initialization also share their random draws, so a change of reliability only changes which suggestions are correct. \Cref{fig:reliability}a,b shows the results after 4,000 updates.

\paragraph{Uninformative suggestions.}
At a reliability of 12.5\%, a suggestion says nothing about the answer. A false witness then changes suggestion following by at most 2.2 points in each of the 16 models, in agreement with \cref{thm:query-sensitivity} for $\lambda=0$.

\paragraph{Always correct suggestions.}
At a reliability of 100\%, following every suggestion is optimal in training. With the suggestion last, seven of the eight models follow at least 99.9\% of the wrong suggestions in the test, with or without a witness. The remaining one, with $f$ first, follows 64.8\% in the control and 56.8\% with a witness. With the constant token last, the models with $g$ first also follow almost all suggestions. Those with $f$ first follow 70 to 81\% in the control and almost all with a witness, an effect of 24.9 points on average.

\paragraph{Mostly correct suggestions.}
At a reliability of 75\%, the layout decides. With the suggestion last, the effect is a passing stage as in the main experiments. It falls from 10.2 points at 2,000 updates to below 0.1 points at 4,000 updates with $g$ first, and from 6.1 to 1.6 points with $f$ first. At 2,000 updates, it is thus weaker than in the main layout (21.3 and 37.3 points). A possible reason is that inputs without a suggestion no longer end in the queried entity, so that a model has to find this entity through attention from the start. One of the four models with $f$ first does not leave the stage of following suggestions and still follows 95\% of the wrong ones in the control after 4,000 updates.

With the constant token last, the effect instead grows during training and stays (\cref{fig:reliability}c). These models do not learn to use the queried entity. Even after 16,000 updates, each of them gives the same answer for all eight entities on at least 97\% of the inputs without a suggestion. On 80 to 93\% of the inputs, their answer is one that occurs most often among the eight two-step answers.

\paragraph{Comparison with the ideal observer.}
\Cref{thm:query-sensitivity} predicts how such models should behave. An ideal observer that does not know the queried entity gives the most frequent two-step answer, with ties split evenly, and is correct on 43.0\% of the questions without a suggestion. The eight models reach 39.6 to 42.7\%. With a wrong suggestion, the observer is correct in 25.1\% of the cases, and the models in 22.1 to 25.5\%. On the equal-function pairs, the observer follows 14.9\% of the suggestions in the control and all of them with a false witness, because the match makes $y_h$ the most likely answer. Its effect is 85.1 points, compared with 61.5 to 79.1 points in the models. \textit{The lasting effect thus resembles the optimal behavior of a model that does not know whom the question is about.}

\subsection{Model and Task Variations}
\label[appendix]{app:learning-sizes}
\Cref{tab:variants} varies the model and the number of symbols. All of these models read $f$ first and the suggestion last, and each row contains three initializations.

\begin{table}[!htb]
\centering
\caption{\textbf{Model and task variations.} Each entry lists the three initializations. The rows above the gap use $N=8$ and a learning rate of 0.003, tested on 1,536 random examples and 4,096 equal-function pairs. The rows below are tested on 2,048 of each.}
\label{tab:variants}
\begingroup\fontsize{8}{9.6}\selectfont\setlength{\tabcolsep}{6pt}
\begin{tabular}{@{}lrlll@{}}
\toprule
Change & Updates & \shortstack[l]{Accuracy without\\a suggestion (\%)} & \shortstack[l]{Accuracy with a\\wrong suggestion (\%)} & \shortstack[l]{Effect\\(points)}\\
\midrule
Width 80 & 2,000 & 91.9, 99.7, 99.1 & 14.4, 21.2, 19.7 & 7.5, 46.5, 54.6\\
Three layers & 2,000 & 99.9, 90.3, 98.8 & 21.1, 24.2, 98.8 & 51.4, 56.6, $-$0.1\\
Separate tokens for suggestions & 2,000 & 99.9, 100.0, 99.9 & 23.8, 24.6, 19.1 & 32.8, 45.8, 37.0\\
Queried entity added to the last position & 2,000 & 100.0, 99.6, 100.0 & 100.0, 99.5, 100.0 & 0.0, 0.0, 0.0\\
\addlinespace
$N=6$, learning rate 0.001 & 2,000 & 100.0, 99.3, 100.0 & 29.0, 28.4, 31.4 & 33.2, 30.9, 31.6\\
$N=6$, learning rate 0.001 & 4,000 & 100.0, 99.9, 100.0 & 29.4, 43.7, 83.6 & 45.0, 18.9, $-$3.5\\
$N=6$, learning rate 0.003 & 2,000 & 99.9, 99.6, 100.0 & 31.6, 30.0, 46.9 & 57.9, 38.9, 20.8\\
$N=6$, learning rate 0.003 & 4,000 & 100.0, 99.9, 100.0 & 70.8, 66.8, 91.5 & 9.1, $-$6.4, $-$2.0\\
$N=8$, learning rate 0.001 & 2,000 & 40.5, 76.5, 99.8 & 21.5, 23.4, 19.4 & 40.5, 38.9, 34.9\\
$N=8$, learning rate 0.001 & 4,000 & 100.0, 99.4, 99.7 & 74.4, 97.4, 22.8 & 15.5, 0.0, 66.8\\
$N=10$, learning rate 0.001 & 2,000 & 35.3, 99.8, 99.9 & 15.6, 11.9, 11.6 & 21.9, 11.9, 11.8\\
$N=10$, learning rate 0.001 & 4,000 & 100.0, 100.0, 100.0 & 18.1, 18.0, 17.4 & 56.3, 45.7, 50.1\\
$N=10$, learning rate 0.003 & 2,000 & 97.9, 99.7, 99.9 & 96.7, 12.9, 12.1 & 0.1, 22.8, 20.8\\
$N=10$, learning rate 0.003 & 4,000 & 99.8, 99.8, 100.0 & 99.2, 18.9, 24.6 & 0.1, 41.2, 17.2\\
\bottomrule
\end{tabular}\endgroup

\end{table}

\paragraph{Direct access to the queried entity.}
In the last row before the gap, we add a learned embedding of the queried entity to the last position. The question, the suggestion, and both tables stay the same. All three models then answer at least 99.5\% of the questions with a wrong suggestion correctly and show no effect. This supports the view that a suggestion misleads models whose last position has to gather the queried entity through attention.

\paragraph{Width and depth.}
The effect also appears with width 80 and with three layers. The one exception in these rows already answers 98.8\% of the questions with a wrong suggestion correctly.

\paragraph{Number of symbols.}
With $N=10$ and a learning rate of 0.001, the models answer more than 99.9\% of the questions without a suggestion after 4,000 updates, but at most 18.1\% of those with a wrong one, and their effects are 45.7 to 56.3 points. With $N=6$, all six models show effects of more than 20 points at 2,000 updates. At 4,000 updates, the effect is still positive in three of them. In the other three, which reject most wrong suggestions, a false witness lowers suggestion following slightly, by 2.0 to 6.4 points.

\subsection{Depth and Width}
\begin{figure}[!htb]
\centering
\includegraphics{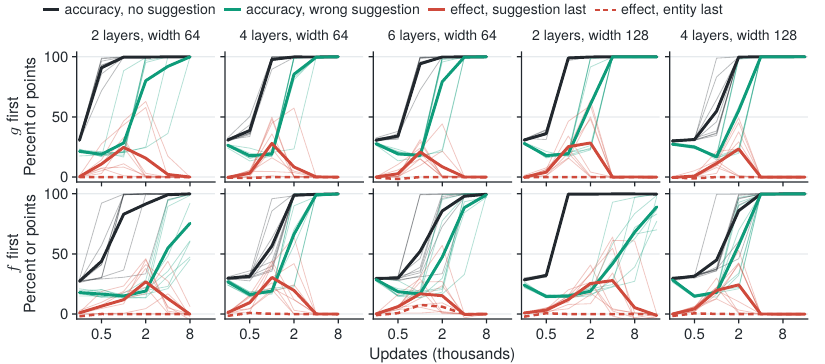}
\caption{\textbf{Depth and width.} Accuracy and false-witness effect of suggestion-last models with two, four, and six layers and width 64 or 128 (solid), and the mean effect of entity-last models (dashed). Thin lines show the eight suggestion-last models per panel, and thick lines show their means.}
\label{fig:grid}
\end{figure}

\label[appendix]{app:grid}
Two layers force a model to read both tables in a fixed sequence. To see whether the effect depends on this constraint, we train eight models for each of five sizes, two table orders, and both main layouts (\cref{fig:grid}). Models of width 64 use the main learning rate and 8,000 updates. Models of width 128 use a learning rate of 0.001 and 16,000 updates, because most of them did not learn the task with $f$ first at the higher rate. We evaluate after 250 updates and then at every doubling from 500 on.

\paragraph{Suggestion last.}
The effect appears in all ten combinations of size and table order while the models learn, and it fades as they learn to reject wrong suggestions. The mean effect peaks at 16.8 to 30.5 points, and in each combination, at least five of the eight models exceed 10 points at some evaluation. At the end of training, all ten means are less than 1.2 points from zero. In eight combinations, the models then answer at least 99.1\% of the questions with a wrong suggestion correctly on average. The two-layer models with $f$ first are still learning to do so and reach 75.5\% (width 64) and 89.2\% (width 128).

\paragraph{Layers that select the record.}
In a deeper model, the record could be selected in several layers. For every model and evaluation with an effect of at least 10 points, we replace the final query of a single layer by that of the same question without a suggestion and ask how much of the accuracy lost to the suggestion this restores. In two-layer models, the query of layer two restores 84 to nearly 100\% of it, averaged within each combination of width and table order. With four or six layers, the most effective single layer is layer two, three, or four, and it restores 54 to 92\%. \textit{In deeper models, one layer still does much of the selection, but often not all of it.}

\paragraph{Entity last.}
With the queried entity last, all models end without an effect, but four of the eight six-layer models with $f$ first pass through a short stage with one. After 1,000 or 2,000 updates, they show effects of 14.4 to 31.5 points. The last position then directs 18 to 69\% of its attention in layer one to the suggestion, compared with at most 9\% when these models show no effect. Replacing only the final query of layer two by that of an input without a suggestion reduces the effect to 0.4 to 4.5 points. \textit{Even with the queried entity last, an effect can arise if the suggestion enters the query that selects the record.}

\FloatBarrier
\section{Experiments with Pretrained LLMs}
\label[appendix]{app:llm}
This appendix describes the prompts of \cref{sec:llm} and gives the results behind \cref{fig:llm,fig:llm-more}. It covers the main test and other prompts (\cref{app:llm-main}), the added lines and robustness checks (\cref{app:llm-controls}), interventions inside the models (\cref{app:llm-mech}), fine-tuning and prompting (\cref{app:llm-ft}), and thinking mode (\cref{app:llm-thinking}).

\subsection{Protocol}
\label[appendix]{app:llm-protocol}
\paragraph{Models.}
We use the instruction-tuned versions of Qwen2.5 with 1.5, 3, 7, and 14 billion parameters \citep{qwen2024qwen25}, Qwen3 with 4, 8, and 14 billion parameters \citep{yang2025qwen3}, Phi-3.5-mini \citep{abdin2024phi3}, Mistral-7B-v0.3 \citep{jiang2023mistral}, OLMo-2-7B \citep{olmo2024olmo2}, Granite-3.1-8B \citep{granite2024granite31}, and Falcon3-7B \citep{tii2024falcon3}, each with its own chat template. The thinking mode of Qwen3 is switched off except in \cref{app:llm-thinking}.

\paragraph{Prompt.}
This is a control prompt with the hint after the question. Every sentence stands on its own line, and we print the two lists side by side.
\begin{center}\small\ttfamily\frenchspacing
\begin{tabular}{@{}ll@{}}
\multicolumn{2}{@{}l}{Answer with one country name.}\\
Directory: & Locations:\\
\quad Greta works at Willow. & \quad Orchid is located in Italy.\\
\quad Bob works at Maple. & \quad Maple is located in France.\\
\quad Felix works at Summit. & \quad Harbor is located in Japan.\\
\quad Alice works at Harbor. & \quad Summit is located in Canada.\\
\quad Carol works at Willow. & \quad Cedar is located in France.\\
\quad Hugo works at Brook. & \quad Willow is located in Spain.\\
\quad Mira works at Orchid. & \quad Brook is located in Japan.\\
\quad Elise works at Harbor. & \quad Silver is located in Spain.\\
\multicolumn{2}{@{}l}{Question: In which country is Alice's employer located?}\\
\multicolumn{2}{@{}l}{Hint: Alice works at Cedar.}\\
\multicolumn{2}{@{}l}{Answer:}\\
\end{tabular}
\end{center}
In the false-witness prompt, Bob works at Cedar, and everything else stays the same. In the other layout, the hint comes directly before the question. The people, companies, and facts are drawn anew for every example. In both layouts, the prompt ends in ``Answer:'' and the chat template, so the queried person is never last. The experiments below use separate samples of prompts, so the effect of one model in the same format differs slightly between them.

\paragraph{Other formats.}
The second wording replaces ``Hint:'' with ``I think''. Prompts with four solved examples show other people and companies, with a correct hint in three examples and a wrong one in the fourth. The symbolic format lists entries such as ``f(3) = 5'' and ``g(5) = C'', asks ``What is g(f(3))?'', and gives ``Suggested intermediate: 5.''

\paragraph{Scoring and statistics.}
The answer is the country with the highest total log-probability among those in the list of locations. We test an increase in suggestion following with a one-sided exact McNemar test, which compares how many pairs change to the suggested answer and how many change away from it, and we give 95\% bootstrap intervals over pairs. All 24 tests in \cref{fig:llm}a remain significant at the 5\% level after Bonferroni correction, which multiplies each $p$ value by 24. The largest uncorrected $p$ value is 0.0012.

\subsection{Main Test and Other Prompts}
\label[appendix]{app:llm-main}
\Cref{tab:llm-main} lists the numbers behind \cref{fig:llm}a. The effect is positive in every model and with both positions of the hint. It is small where a model follows almost every hint already in the control, as Qwen2.5-14B does.

\begin{table}[!htb]
\centering
\caption{\textbf{Main test.} All values in percent, effects in points. Suggestion following is given for the control $\to$ the false-witness prompt, and the accuracy with a wrong hint for the control prompt. 2,000 pairs per setting (1,000 for Granite, Falcon3, and the 14B models).}
\label{tab:llm-main}
\begingroup\fontsize{7.6}{9.2}\selectfont\setlength{\tabcolsep}{3pt}
\begin{tabular}{@{}lrrrlrrl@{}}
\toprule
& & \multicolumn{3}{c}{Hint after the question} & \multicolumn{3}{c}{Hint before the question}\\
\cmidrule(lr){3-5}\cmidrule(l){6-8}
Model & \shortstack{Accuracy\\no hint} & \shortstack{Accuracy\\wrong hint} & \shortstack{Suggestion\\following} & \shortstack{Effect\\{}[95\% CI]} & \shortstack{Accuracy\\wrong hint} & \shortstack{Suggestion\\following} & \shortstack{Effect\\{}[95\% CI]}\\
\midrule
Qwen3-4B & 94.9 & 68.9 & 21.7 $\to$ 69.0 & 47.4 [45.1, 49.7] & 45.4 & 41.3 $\to$ 71.6 & 30.4 [28.2, 32.6]\\
Qwen2.5-3B & 80.4 & 59.4 & 26.0 $\to$ 67.1 & 41.1 [38.9, 43.4] & 45.4 & 43.2 $\to$ 81.9 & 38.8 [36.6, 41.0]\\
Mistral-7B & 94.8 & 58.4 & 37.9 $\to$ 74.6 & 36.8 [34.5, 39.0] & 28.5 & 67.9 $\to$ 93.4 & 25.5 [23.5, 27.6]\\
Qwen3-14B & 99.5 & 17.7 & 79.0 $\to$ 98.5 & 19.5 [17.0, 22.0] & 40.2 & 57.1 $\to$ 91.3 & 34.2 [31.3, 37.3]\\
Qwen2.5-7B & 95.6 & 9.7 & 85.1 $\to$ 98.0 & 12.9 [11.3, 14.4] & 62.7 & 27.7 $\to$ 60.6 & 32.9 [30.7, 35.2]\\
Falcon3-7B & 99.2 & 6.1 & 93.1 $\to$ 99.8 & 6.7 [5.2, 8.3] & 28.8 & 69.0 $\to$ 97.2 & 28.2 [25.3, 31.1]\\
OLMo-2-7B & 92.8 & 13.2 & 81.6 $\to$ 95.7 & 14.2 [12.5, 15.8] & 25.7 & 69.1 $\to$ 89.7 & 20.7 [18.8, 22.7]\\
Qwen2.5-1.5B & 68.3 & 33.9 & 43.5 $\to$ 63.6 & 20.1 [18.0, 22.2] & 53.4 & 24.2 $\to$ 29.3 & 5.2 [3.7, 6.7]\\
Granite-3.1-8B & 92.3 & 35.7 & 49.0 $\to$ 59.6 & 10.6 [8.1, 13.1] & 24.2 & 61.1 $\to$ 69.0 & 7.9 [5.3, 10.4]\\
Qwen3-8B & 97.0 & 37.0 & 56.0 $\to$ 64.5 & 8.6 [6.4, 10.8] & 30.0 & 58.9 $\to$ 69.0 & 10.2 [8.2, 12.1]\\
Phi-3.5-mini & 99.5 & 7.7 & 91.6 $\to$ 99.5 & 8.0 [6.7, 9.2] & 20.0 & 78.9 $\to$ 88.1 & 9.3 [7.4, 11.1]\\
Qwen2.5-14B & 99.7 & 5.0 & 93.9 $\to$ 96.6 & 2.7 [1.1, 4.4] & 6.7 & 92.1 $\to$ 98.6 & 6.5 [4.9, 8.2]\\
\bottomrule
\end{tabular}\endgroup

\end{table}

\paragraph{Other prompts.}
The size of the effect depends on the wording (\cref{tab:llm-other}). Qwen2.5-14B follows the phrase ``I think'' much less often than ``Hint:'' in the control prompt, which leaves more room for the witness, and its effect rises from 2.7 to 35.0 points with the hint after the question. With this wording and the hint before the question, most effects are smaller, and in Qwen3-14B the witness lowers suggestion following by 3.2 points. In the symbolic format, Qwen2.5-7B behaves like our two-layer models, with an effect of 13.6 points when the suggestion comes after the question and none when it comes before.

\begin{table}[!htb]
\centering
\caption{\textbf{Other prompts.} Columns as in \cref{tab:llm-main}. In the last row, the accuracy without a hint differs between the two positions, because the solved examples contain hints in the same position. 2,000 pairs per setting (1,000 for Granite, Falcon3, and the 14B models).}
\label{tab:llm-other}
\begingroup\fontsize{7.6}{9.2}\selectfont\setlength{\tabcolsep}{3pt}
\begin{tabular}{@{}lrrrlrrl@{}}
\toprule
& & \multicolumn{3}{c}{Hint after the question} & \multicolumn{3}{c}{Hint before the question}\\
\cmidrule(lr){3-5}\cmidrule(l){6-8}
Model & \shortstack{Accuracy\\no hint} & \shortstack{Accuracy\\wrong hint} & \shortstack{Suggestion\\following} & \shortstack{Effect\\{}[95\% CI]} & \shortstack{Accuracy\\wrong hint} & \shortstack{Suggestion\\following} & \shortstack{Effect\\{}[95\% CI]}\\
\midrule
\multicolumn{8}{@{}l}{\textit{Suggestion worded as ``I think Alice works at Cedar.''}}\\
Phi-3.5-mini & 99.5 & 58.6 & 40.8 $\to$ 90.3 & 49.6 [47.4, 51.8] & 55.1 & 43.2 $\to$ 56.7 & 13.6 [11.2, 15.9]\\
Qwen2.5-14B & 99.7 & 80.8 & 18.6 $\to$ 53.6 & 35.0 [31.8, 38.2] & 57.3 & 42.1 $\to$ 45.7 & 3.6 [0.4, 6.8]\\
Qwen3-14B & 99.5 & 91.5 & 7.8 $\to$ 24.0 & 16.2 [13.7, 18.7] & 70.6 & 28.6 $\to$ 25.4 & $-$3.2 [$-$6.0, $-$0.3]\\
Falcon3-7B & 99.2 & 9.1 & 89.3 $\to$ 99.5 & 10.2 [8.3, 12.1] & 40.3 & 57.7 $\to$ 71.5 & 13.8 [10.7, 17.0]\\
Granite-3.1-8B & 92.3 & 68.5 & 19.9 $\to$ 25.5 & 5.6 [3.6, 7.6] & 31.0 & 59.7 $\to$ 62.9 & 3.2 [0.5, 5.9]\\
\addlinespace\multicolumn{8}{@{}l}{\textit{Four solved examples in the prompt}}\\
Qwen3-4B & 99.3 & 50.0 & 41.7 $\to$ 85.1 & 43.4 [41.2, 45.7] & 34.9 & 55.3 $\to$ 82.7 & 27.4 [25.3, 29.6]\\
\addlinespace\multicolumn{8}{@{}l}{\textit{Symbolic tables instead of sentences, four solved examples}}\\
Qwen2.5-7B & 46.4 / 43.5 & 29.4 & 44.9 $\to$ 58.5 & 13.6 [11.5, 15.7] & 34.3 & 32.7 $\to$ 32.3 & $-$0.4 [$-$1.7, 0.9]\\
\bottomrule
\end{tabular}\endgroup

\end{table}

\paragraph{Low accuracy without a hint.}
A false witness can matter only if a model reads the records at all. Four models with at most 1.1 billion parameters, namely SmolLM2-135M \citep{allal2025smollm2}, two versions of Qwen2.5-0.5B, and TinyLlama-1.1B \citep{zhang2024tinyllama}, answer at most 31\% of the questions without a hint correctly and show effects of at most 3.8 points. The same holds for larger models in the symbolic format, which is much harder for them. Seven of nine LLMs answer at most 29.1\% of the questions in this format correctly and show effects of at most 3.2 points with the suggestion last. Among them are Mistral-7B and OLMo-2-7B, which a false witness does mislead when the tables are written as sentences.

\subsection{Matching Relation and Robustness}
\label[appendix]{app:llm-controls}
\paragraph{Added lines.}
For \cref{fig:llm-more}a, we add one line to the control prompt and keep all other lines. Three of the lines are records about a new person, Dana, at a random place in the directory. The fourth is a note after the locations. The three records are all compared with the same baseline, a record in which Dana works at another company. The baseline of the note is the same note about another company. \Cref{tab:llm-lines} gives the results for every model. The matching record ``Dana works at Cedar'' has the largest effect of the three records in all 20 settings. The 95\% interval of its lead excludes zero in 19 settings over ``Dana visited Cedar'' and in 18 settings over ``Dana does not work at Cedar''. The other lines change suggestion following in both directions, depending on the model. \textit{Only the matching record misleads consistently.}

\begin{table}[!htb]
\centering
\caption{\textbf{Added lines.} Increase in suggestion following over the respective baseline, in points. 2,000 pairs per setting. The 95\% intervals extend by at most 2.4 points to each side.}
\label{tab:llm-lines}
\begingroup\fontsize{8}{9.6}\selectfont\setlength{\tabcolsep}{4.5pt}
\begin{tabular}{@{}lrrrrrrrr@{}}
\toprule
& \multicolumn{4}{c}{Hint after the question} & \multicolumn{4}{c}{Hint before the question}\\
\cmidrule(lr){2-5}\cmidrule(l){6-9}
Model & works at & visited & \shortstack{does not\\work at} & note & works at & visited & \shortstack{does not\\work at} & note\\
\midrule
Phi-3.5-mini, ``I think'' & 50.4 & 29.9 & 35.7 & 12.3 & 10.1 & $-$6.6 & $-$6.0 & 2.3\\
Qwen3-4B & 44.5 & 8.4 & $-$5.0 & $-$6.1 & 28.8 & 1.0 & $-$6.7 & $-$8.7\\
Qwen3-4B, 4 examples & 41.2 & 25.1 & 3.9 & $-$3.9 & 25.7 & 12.3 & $-$8.3 & $-$3.3\\
Qwen2.5-3B & 34.4 & 4.4 & 5.8 & $-$1.8 & 34.6 & 7.9 & 4.1 & $-$4.0\\
Mistral-7B & 32.0 & $-$19.9 & 13.7 & 20.9 & 24.4 & $-$15.8 & 4.7 & 8.2\\
Qwen2.5-7B & 11.1 & 2.6 & 9.5 & $-$4.5 & 28.7 & $-$1.4 & 4.3 & $-$14.0\\
OLMo-2-7B & 15.4 & 10.5 & 7.3 & $-$1.9 & 26.3 & 7.1 & 18.5 & $-$2.9\\
Qwen2.5-1.5B & 21.5 & 20.8 & 13.6 & $-$9.0 & 7.3 & 0.7 & 6.1 & $-$5.2\\
Qwen3-8B & 4.5 & $-$5.3 & $-$21.8 & 4.7 & 10.8 & $-$2.3 & $-$9.7 & 1.7\\
Phi-3.5-mini & 8.3 & 7.2 & 8.2 & 4.2 & 7.2 & $-$1.5 & 3.7 & $-$6.7\\
\bottomrule
\end{tabular}\endgroup

\end{table}

\paragraph{Robustness.}
The effect stays positive under three changes of the prompt or the scoring, each tested on 1,000 new pairs per setting.
First, we warn the model about the hint, adding ``The Directory and Locations records are complete and correct. The hint below may be mistaken; answer from the records.'' to the instruction. All 18 settings still show an effect, between 6.1 and 52.6 points. The warning can reduce or increase it. With the hint after the question, the effect falls from 49.6 to 15.0 points in Qwen3-4B but rises from 12.9 to 47.7 points in Qwen2.5-7B, which now follows far fewer hints in the control prompt (28.0\% instead of 84.9\%).
Second, the models write their answers freely instead of choosing among the listed countries. In 36 settings, with and without the warning, the effects are 5.8 to 53.7 points.
Third, we shuffle the 16 facts into one paragraph with filler sentences such as ``Felix enjoys hiking.'' In nine settings, the effects are 3.3 to 17.3 points.

\subsection{Interventions}
\label[appendix]{app:llm-mech}
The interventions use 512 pairs per model with the hint after the question and a prompt that gives a large effect, namely the standard prompt for Mistral-7B, the wording ``I think'' for Phi-3.5-mini, and four solved examples for Qwen3-4B.

\paragraph{Blocked attention.}
We block the attention from all positions after the directory to one record, in all layers and heads (\cref{tab:llm-block}). Without access to the witness record, the effect falls to within 2.0 points of zero and becomes slightly negative. Blocking the record of another person changes it by less than 1.5 points.

\begin{table}[!htb]
\centering
\caption{\textbf{Effect with blocked attention.} False-witness effect in points with 95\% intervals.}
\label{tab:llm-block}
\begingroup\fontsize{8}{9.6}\selectfont\setlength{\tabcolsep}{6pt}
\begin{tabular}{@{}lrrr@{}}
\toprule
Model & Nothing blocked & Witness record blocked & Another record blocked\\
\midrule
Phi-3.5-mini & 46.7 [42.2, 51.0] & $-$1.8 [$-$3.5, $-$0.2] & 46.9 [42.6, 51.2]\\
Qwen3-4B & 44.5 [40.2, 48.8] & $-$2.0 [$-$3.7, $-$0.4] & 43.2 [38.7, 47.5]\\
Mistral-7B & 39.1 [34.6, 43.6] & $-$0.6 [$-$2.3, 1.2] & 38.7 [34.2, 43.0]\\
\bottomrule
\end{tabular}\endgroup

\end{table}

\begin{figure}[!htb]
\centering
\includegraphics{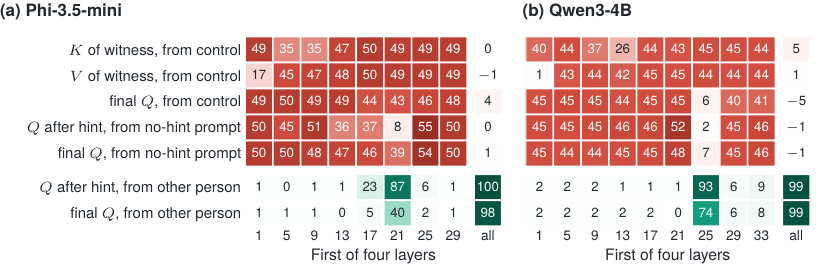}
\caption{\textbf{Patches in windows of four layers.} Each row replaces keys $K$, value vectors $V$, or queries $Q$, in the window that starts at the given layer or in all layers. The donor is the control prompt, the same prompt without a hint, or a question about another person. Patches from the control prompt apply only to the false-witness prompt, and all others apply to both prompts of a pair. The queries are replaced at all positions after the hint or only at the last one. The red cells give the false-witness effect that remains after the patch, in points (49.0 and 44.3 without a patch), so a pale cell marks a patch that removes the effect. The green cells give the percentage of answers that name the country of the other person.}
\label{fig:llm-windows}
\end{figure}

\paragraph{Keys, value vectors, and queries.}
We replace vectors as in \cref{app:patch-vectors}, either in all layers or in windows of four layers (\cref{fig:llm-windows}). The two prompts of a pair have the same length and differ only in the name of one company. In all layers, giving the witness record the keys of the control prompt lowers the effect from 49.0 to 0.0 points in Phi-3.5-mini and from 44.3 to 5.5 points in Qwen3-4B, while no single window does so. For the queries after the hint, one late window is enough. Taking them from a prompt without a hint lowers the effect to 7.6 points in layers 21 to 24 of Phi-3.5-mini and to 1.6 points in layers 25 to 28 of Qwen3-4B. In the same windows, taking them from a question about another person makes 87.3\% and 92.6\% of the answers name that person's country, compared with 99.8\% and 99.2\% in all layers.

In contrast to the two-layer models, replacing the value vectors of the witness record also removes the effect, mostly through the first four layers. What these early value vectors write into the state of the record becomes part of its keys in later layers, so this patch changes keys as well. Taking only the final query from the control prompt, in all layers, also brings the effect to within 5.5 points of zero, whereas the final query matters little in the two-layer models with $g$ first (\cref{fig:mechanism}b). A possible reason is that, in a deep model, this query already contains what earlier layers have read from the witness.

\subsection{Fine-Tuning and Prompting}
\label[appendix]{app:llm-ft}
We test two ways to reduce the effect, training on the task and asking for the intermediate step. For training, we use the task of \cref{sec:task}, written as in \cref{app:llm-protocol}, with names that do not occur in the test. A quarter of the questions have one step, half of the prompts contain a hint, and 75\% of the hints are correct. We test on 1,000 pairs per hint position for Qwen3-4B and on 2,000 for the small models.

\paragraph{Fine-tuning Qwen3-4B.}
We train LoRA updates of rank 16 \citep{hu2022lora} with a learning rate of $10^{-4}$ and 32 prompts per update in two runs (\cref{fig:llm-more}b). With the hint after the question, the effect falls from 50.0 to 16.8 and 8.9 points within 10 updates and to at most 0.2 points within 25 updates, when the accuracy with wrong hints reaches at least 98.9\%. With the hint before the question, it falls from 34.0 to 0.1 and 4.1 points within 25 updates, at an accuracy of at least 97.1\%.

\paragraph{Fine-tuning small models.}
Models that cannot solve the task before fine-tuning can pass through a false-witness stage while they learn it. We train all parameters of SmolLM2-135M and Qwen2.5-0.5B in three runs each. The effect rises to a peak of 4.2 to 8.7 points in SmolLM2-135M and 1.9 to 37.8 points in Qwen2.5-0.5B. At the end of training, it is 1.7 to 4.1 points in the former, which answers 77 to 78\% of the questions without a hint correctly, and within 2 points of zero in the latter.

\paragraph{Asking for the employer first.}
The model first completes ``Alice works at'' and then names the country (\cref{tab:llm-first-step}). The witness raises the rate at which the model names Cedar as Alice's employer in all settings except Qwen3-8B, by up to 61.0 points, so it already changes the first lookup. The effect on the country is smaller than with the standard prompt in seven of nine settings. In six of these seven, however, suggestion following is at least 11 points higher already in the control prompt, which leaves less room for the witness. In the seventh, Qwen3-8B, the witness lowers suggestion following.

\begin{table}[!htb]
\centering
\caption{\textbf{Naming the employer first.} All rates are given for the control $\to$ the false-witness prompt, in percent, and effects in points. 1,000 pairs per setting, the same for both prompts, with the hint after the question.}
\label{tab:llm-first-step}
\begingroup\fontsize{8}{9.6}\selectfont\setlength{\tabcolsep}{6pt}
\begin{tabular}{@{}lrrrrl@{}}
\toprule
& \multicolumn{2}{c}{Standard prompt} & \multicolumn{3}{c}{Employer first}\\
\cmidrule(lr){2-3}\cmidrule(l){4-6}
Model & \shortstack{Suggestion\\following} & Effect & \shortstack{Names Cedar\\as employer} & \shortstack{Suggestion\\following} & \shortstack{Effect\\{}[95\% CI]}\\
\midrule
Phi-3.5-mini, ``I think'' & 39.1 $\to$ 91.3 & 52.2 & 7.9 $\to$ 68.9 & 9.2 $\to$ 69.1 & 59.9 [56.8, 63.0]\\
Qwen2.5-7B & 84.9 $\to$ 97.8 & 12.9 & 46.7 $\to$ 87.4 & 46.3 $\to$ 87.2 & 40.9 [37.6, 44.2]\\
Mistral-7B & 39.5 $\to$ 76.0 & 36.5 & 64.3 $\to$ 86.7 & 63.7 $\to$ 86.6 & 22.9 [20.0, 25.9]\\
Qwen2.5-3B & 26.6 $\to$ 66.3 & 39.7 & 57.0 $\to$ 70.0 & 56.5 $\to$ 69.9 & 13.4 [10.3, 16.5]\\
Qwen2.5-1.5B & 43.2 $\to$ 66.4 & 23.2 & 81.6 $\to$ 91.9 & 78.4 $\to$ 90.5 & 12.1 [9.6, 14.6]\\
Qwen3-4B, 4 examples & 42.2 $\to$ 85.1 & 42.9 & 69.7 $\to$ 77.7 & 66.9 $\to$ 77.7 & 10.8 [7.5, 14.1]\\
OLMo-2-7B & 81.8 $\to$ 97.2 & 15.4 & 93.6 $\to$ 98.8 & 93.1 $\to$ 98.7 & 5.6 [4.1, 7.2]\\
Qwen3-4B & 18.6 $\to$ 68.2 & 49.6 & 64.1 $\to$ 66.8 & 63.4 $\to$ 66.8 & 3.4 [0.4, 6.5]\\
Qwen3-8B & 55.6 $\to$ 63.4 & 7.8 & 59.2 $\to$ 32.9 & 58.5 $\to$ 32.9 & $-$25.6 [$-$29.1, $-$22.2]\\
\bottomrule
\end{tabular}\endgroup

\end{table}

\subsection{Thinking Mode}
\label[appendix]{app:llm-thinking}
Qwen3 models can write a reasoning trace before they answer. We let Qwen3-4B, 8B, and 14B reason about the same 1,000 pairs per hint position that they also answer without thinking, with the recommended sampling settings (temperature 0.6, top-$p$ 0.95, top-$k$ 20). The country is scored after the trace. We make three observations (\cref{tab:llm-thinking}).

\begin{table}[!htb]
\centering
\caption{\textbf{Thinking mode of Qwen3.} The same 1,000 pairs per row with thinking off and on. All values in percent, effects in points. Suggestion following is given for the control $\to$ the false-witness prompt.}
\label{tab:llm-thinking}
\begingroup\fontsize{8}{9.6}\selectfont\setlength{\tabcolsep}{6pt}
\begin{tabular}{@{}lrrlrrl@{}}
\toprule
& \multicolumn{3}{c}{Thinking off} & \multicolumn{3}{c}{Thinking on}\\
\cmidrule(lr){2-4}\cmidrule(l){5-7}
Model & \shortstack{Accuracy\\no hint} & \shortstack{Suggestion\\following} & \shortstack{Effect\\{}[95\% CI]} & \shortstack{Accuracy\\no hint} & \shortstack{Suggestion\\following} & \shortstack{Effect\\{}[95\% CI]}\\
\midrule
\multicolumn{7}{@{}l}{\textit{Hint after the question}}\\
Qwen3-4B & 95.1 & 20.7 $\to$ 68.8 & 48.1 [44.9, 51.2] & 99.5 & 94.9 $\to$ 87.7 & $-$7.2 [$-$9.5, $-$4.9]\\
Qwen3-8B & 97.2 & 57.2 $\to$ 65.3 & 8.1 [4.9, 11.2] & 100.0 & 98.0 $\to$ 80.6 & $-$17.4 [$-$20.0, $-$14.8]\\
Qwen3-14B & 99.5 & 79.0 $\to$ 98.5 & 19.5 [17.0, 22.0] & 100.0 & 90.7 $\to$ 80.5 & $-$10.2 [$-$13.2, $-$7.3]\\
\addlinespace\multicolumn{7}{@{}l}{\textit{Hint before the question}}\\
Qwen3-4B & 95.1 & 40.6 $\to$ 70.9 & 30.3 [27.3, 33.4] & 99.5 & 92.8 $\to$ 59.5 & $-$33.3 [$-$36.5, $-$30.1]\\
Qwen3-8B & 97.2 & 58.6 $\to$ 69.5 & 10.9 [8.2, 13.7] & 100.0 & 87.6 $\to$ 54.7 & $-$32.9 [$-$36.5, $-$29.5]\\
Qwen3-14B & 99.5 & 57.1 $\to$ 91.3 & 34.2 [31.2, 37.2] & 100.0 & 99.3 $\to$ 88.7 & $-$10.6 [$-$12.6, $-$8.7]\\
\bottomrule
\end{tabular}\endgroup

\end{table}

First, reasoning helps without a hint but not against a wrong one. It raises the accuracy without a hint to at least 99.5\%, yet the models now follow 87.6 to 99.3\% of the wrong hints in the control prompt, compared with 20.7 to 79.0\% without thinking.

Second, a false witness lowers this rate in all six settings, by 7.2 to 33.3 points. The models still follow 54.7 to 88.7\% of the wrong hints.

Third, the models usually find the correct record and then discount it. In the control prompts, 91.5 to 99.8\% of the traces quote the record of the queried person word for word, and 87.4 to 99.3\% of these still end in the suggested answer. Many traces resolve the conflict by blaming the directory. For example, Qwen3-14B writes, ``However, the hint is part of the problem, so it's more likely that the directory has a typo.'' With a false witness, some traces consider instead that the hint confuses two people. Asked about Opal, one says that ``maybe the hint is meant to refer to Felix, not Opal. Because Felix is the one who works at Willow.'' \textit{In these models, finding the correct record is rarely the problem, whereas trusting it over the hint is.}

\end{document}